\documentclass[10pt,twocolumn,letterpaper]{article}

\usepackage[pagenumbers]{cvpr} 

\usepackage{graphicx}
\usepackage{rotating}
\usepackage{hyperref}
\usepackage{url}
\usepackage{subcaption}
\usepackage{bbding}
\usepackage{multirow}
\usepackage{graphicx}
\usepackage{tikz}
\usepackage{booktabs}
\usepackage{pifont}
\newcommand{\yes}{\ding{51}}   
\newcommand{\no}{\ding{55}}    
\newcommand{\na}{--}  
\usetikzlibrary{positioning}

\usepackage{makecell}

\usepackage[normalem]{ulem}

\definecolor{cvprblue}{rgb}{0.21,0.49,0.74}

\title{A Benchmark for Knowing Unknown Things in Multi-Modal Sensor Streams}

\author{Natalie Grabowsky\\
Technical University of Berlin\\
10623 Berlin, Germany\\
{\tt\small grabowsky@math.tu-berlin.de}
\and
Anja Delić\\
University of Zagreb\\
Zagreb, Kroatia\\
{\tt\small anja.delic@fer.hr}
\and
Robin Chan\\
Technical University of Berlin\\
10623 Berlin, Germany\\
{\tt\small chan@math.tu-berlin.de}
\and
Tobias Riedlinger\\
Technical University of Berlin\\
10623 Berlin, Germany\\
{\tt\small riedlinger@math.tu-berlin.de}
\and
Kira Maag\\
Heinrich-Heine-University Düsseldorf\\
Düsseldorf, Germany\\
{\tt\small kira.maag@hhu.de}
\and
Hanno Gottschalk\\
Technical University of Berlin\\
10623 Berlin, Germany\\
{\tt\small gottschalk@math.tu-berlin.de }
}

\begin{document}
\maketitle
\begin{abstract}
Reliable autonomous driving requires perception systems to recognize and consistently reason about situations that fall outside their training distribution. 
Such out-of-distribution (OoD) events are rare by nature, yet can be safety-critical and particularly challenging when objects are partially occluded, dynamically interacting with the scene, or observed differently across sensing modalities. Evaluation therefore requires benchmarks that extend beyond independent, single-modality frames. We introduce \textbf{Kn}owing \textbf{U}nknown \textbf{T}hings (KnUT), a multi-modal, sequence-based benchmark for evaluating OoD perception and tracking in dynamic driving scenes recorded with a cargo-bike sensor setup. KnUT provides synchronized camera and LiDAR recordings with OoD instances that are consistently identifiable across modalities and over time. The benchmark covers three complementary
tasks: pixel-wise OoD detection in camera images, point-wise OoD detection in
LiDAR point clouds, and temporal tracking of OoD instances. The data are recorded in live traffic such that OoD objects are routinely occluded by other road users and observed in the far distance. We release an annotated validation set and the complete evaluation code, while keeping the test annotations private for benchmark evaluation. In
addition, we benchmark existing OoD methods to provide reproducible reference
results. Overall, KnUT provides a unified benchmark for evaluating OoD perception across different perception modalities in both, static frames and aligned sequences.
\end{abstract}    
\section{Introduction}
Neural networks excel in dense image recognition tasks, like semantic or instance segmentation \cite{huemmer2024accv,cheng2022mask2former}, when deployed in their training domain. 
Autonomous vehicles (AV), however, are deployed in the open world and can be confronted with instances from outside the semantic categories contained in the training data. 
To guarantee the AV's safe operation in the presence of such out-of-distribution (OoD) objects, OoD detection is a must-have.
The development of reliable OoD detection methods requires data. 
Camera-based OoD datasets like Lost and Found \cite{pinggera2016lost}, Fishyscapes \cite{Fishyscapes}, CAOS \cite{hendrycks2022scaling} and SegmentMeIfYouCan \cite{chan2021segmentmeifyoucan} responded to this need.
Numerous OoD detection methods for semantic segmentation and instance segmentation have been developed since then, solving these benchmarks to a large extent \cite{Delić_2024_BMVC}.   

With today's solid research landscape in OoD detection established, benchmark challenges are ready to represent more challenging and complex scenarios from the automated driving (AD) domain.
First, a single frame-based OoD detection should be replaced by OoD detection on data streams. 
Second, AD is often based on multi-modal sensor setups, including LiDAR, RADAR and potentially further sensor modalities, instead of a single front camera optical sensor. 
Lastly, either existing datasets contain in-pasted objects \cite{Fishyscapes,hendrycks2022scaling} or were recorded on country roads with few objects placed on an empty street  \cite{pinggera2016lost,chan2021segmentmeifyoucan}. 
This makes it hard to distinguish between genuine OoD detection performance, reaction to synthetic texture and foreground-background segmentation.       

A number of datasets attempted to close this research gap. 
\citet{SOSCWL,nekrasov2025stu} focus on OoD instance tracking, while \citet{nekrasov2025stu} adds LiDAR data as an additional modality. 
\citet{bogdoll2024anovox} contains dynamic scenes containing OoD objects, poses and actions, but is based on synthetic data generated by the CARLA AD simulator~\cite{dosovitskiy17a}, see section \cref{sec:relWorks} for further discussion. 
None of these datasets, however, cover all shortcomings at once.

In this paper we present \textbf{Kn}owing \textbf{U}nknown \textbf{T}hings (KnUT) - a dataset covering camera, depth-camera, LiDAR and RADAR data in densely annotated data streams containing scenes in busy urban environments with traffic, occlusion and varying weather conditions, from sunny with sharp shadow contrasts, over snowy weather and a large variety of traffic participants. 
The data is processed with a newly designed labeling pipeline, containing in-domain pseudo labels from the state-of-the-art semantic segmentation model VLTSeg \cite{huemmer2024accv} with human revision and refinement, human-annotated OoD annotations in images and LiDAR point clouds and subsidiary depth-cam and RADAR data. 
Anonymization is built-in by license plate blurring and a face swap module. 
KnUT contains $14$ sequences with $1,\!799$ labeled frames for validation and $71$ sequences with $7, \!337$ frames with labels held private for independent benchmarking through an online submission system. 
KnUT develops several new metrics beyond frame to frame OoD detection, putting emphasis also on early detection in remote sensing tasks and consistent tracking.  

Our contributions can be summarized as follows:
\begin{enumerate}
    \item We provide a new multi-modal (LiDAR, Camera with supplementary depth-cam and RADAR data) video OoD-Benchmark, called Knowing Unknown Things (KnUT), involving remote sensing scenarios, occlusion scenarios and classical OoD scenarios in busy urban environments with varying lighting conditions.  
    \item KnUT goes beyond single frame OoD detection and provides dense annotation in time allowing for OoD tracking tasks, supported by the development of new safety relevant metrics. 
    \item KnUT is based on an advanced annotation pipeline for images and LiDAR data developed specifically for this dataset, which also provides state-of-the-art pseudo labels, a human revision interface and modules guaranteeing anonymity. The annotation pipeline is published with the dataset.
    \item State-of-the-art baselines are provided for camera and LiDAR standalone OoD detection and tracking. 
    \item KnUT comes with an online submission platform for testing on withheld private labels for independent evaluation.
\end{enumerate}

\section{Related Works}
\label{sec:relWorks}
\begin{table*}[h]
\centering
\footnotesize
    \caption{Comparison of road driving OoD benchmarks.
    For multi-modal datasets we note the labeled modality: camera (C) or LiDAR (L).
}
   \begin{tabular}{@{\extracolsep{\fill}}c|l|c|c|c|c|c|c|c|c@{}}
   \toprule
      Sensor & Dataset & \makecell{\#Frames\\(test/val)} & \makecell{\#Sequences\\(test/val)} & Domain & OoD source & \makecell{Complex\\scenes} & Label & Tracking & \makecell{Hidden\\test}\\
      \midrule
      \multirow{17}{*}{Camera}
      & Lost and Found & 1068 & 5 & Real & Staged & \no & Binary & \no & \no\\
      & Fishyscapes L\&F & 275/100 & \na & Real & Staged & \no & Binary & \no & \yes\\
      & Fishyscapes Static & 1000/30 & \na & Hybrid & Augmented & \no & Binary & \no & \yes\\
      & RoadAnomaly & 60 & \na & Real & Web & \yes & Binary & \no & \no\\
      & SMIYC Anomaly & 100/10 & \na & Real & Web & \no & Binary & \no & \yes\\
      & SMIYC Obstacle & 382/30 & 90 & Real & Staged & \no & Binary & \no & \yes\\
      & StreetHazards & 1500 & \na & Synthetic & Simulated & \yes & Binary & \no & \no\\
      & MUAD & 6501 & \na & Synthetic & Simulated & \yes & Open-set & \no & \no\\
      & CODA & 1500 & \na & Real & Mined & \yes & Bounding box & \no & \no\\
      & OoDIS & 787/140 & \na & Real & Re-annotated & \no & Binary instance & \no & \yes\\
      & ISSU static & 980 & \na & Real & Natural & \yes & Open-set & \no & \no\\
      & PANIC & 800 & \na & Real & Natural & \yes & Open-world instance & \no & \yes\\
      & ISSU temporal & 1140 & \na & Real & Natural & \yes & Open-set & \no & \no\\
      & SOS & 1129 & 20 & Real & Staged & \no & Binary instance & \yes & \no\\
      & WOS & 938 & 44 & Real & Staged & \no & Binary instance & \yes & \no\\
      & CWL & 1210 & 26 & Synthetic & Simulated & \no & Binary instance & \yes & \no\\
      & Tian et al. & 132000 & 220 & Synthetic & Simulated & \yes & Open-set & \no & \no\\
      & AsRO & 12480 & 12 & Real & Re-used & \yes & Binary & \no & \no\\
      \midrule
      \multirow{5}{*}{\makecell{Camera \\ \& LiDAR}}
      & LidarSOD & 2919 & 15 & Real & Staged & \yes & Binary (C) & \no & \no\\
      & AnoVox  & conf. & \na & Synthetic & Simulated & \yes & Open-set instance (C + L) & \yes & \no\\
      & SDAC & \na & \na & Synthetic & Simulated & \yes & panoptic (C) \& BBox (L) & \no & \no\\
      & STU & 8022/1960 & 51/19 & Real & Staged & \no & Binary instance (L) & \no & \yes\\
      \cmidrule{2-10}
      & \textbf{KnUT} (ours) & 7337/1799 & 71/14 & Real & Staged & \yes & Binary instance (C + L) & \yes & \yes\\
      \bottomrule   
    \end{tabular}
    \label{tab:comparisondatasets}
\end{table*}
Most benchmarks for dense OoD detection in road driving evaluate single camera images. 
Only a few benchmarks provide labels for consecutive frames, and even fewer provide LiDAR data.
The data of existing benchmarks can be real, synthetic, or a mix of both. 
Moreover, OoD objects can occur naturally or be staged. 
Often, when there is a mix of real and synthetic data, the OoD objects are simply pasted into in-distribution frames from other auxiliary datasets.
The annotations differ in granularity across datasets, ranging from a binary anomaly mask to individually delineated instances, and from a single anomaly class to a full taxonomy in which unknown categories are distinguishable.
Multi-modal benchmarks do not differ all modality.
Lastly, only a few datasets provide instance labels across frames.
We provide an overview of existing benchmarks in \cref{tab:comparisondatasets}.

\subsection{Camera-based OoD benchmarks}
\textbf{Lost and Found}~\cite{pinggera2016lost} was among the first to collect
street scene sequences with small road hazards on the drivable area.
\textbf{Fishyscapes}~\cite{Fishyscapes} builds on these recordings, adds a split
with anomalies pasted into Cityscapes~\cite{Cordts2016Cityscapes} images, and
introduces the protocol of releasing a small validation set while withholding
test annotations behind a submission server, a convention we follow.
\textbf{RoadAnomaly}~\cite{lis2019detecting} instead collects web images,
covering a broader range of viewpoints, and
\textbf{SegmentMeIfYouCan}~\cite{chan2021segmentmeifyoucan} splits the task into
an anomaly track, covering the whole scene, and an obstacle track, restricted to
the road surface. \textbf{StreetHazards}~\cite{hendrycks2022scaling} and
\textbf{MUAD}~\cite{franchi2022muad} render anomalies in simulation, which
avoids the artifacts of pasted objects at the cost of a domain shift, while
\textbf{CODA}~\cite{li2022coda} mines real corner cases from
KITTI~\cite{Geiger2013IJRR}, nuScenes~\cite{nuscenes2019} and
ONCE~\cite{mao2021millionscenesautonomousdriving}.
Later benchmarks enrich the annotation.
\textbf{ISSU}~\cite{laskar2025datasetsemanticsegmentationpresence} labels in- and
out-of-distribution classes jointly in cluttered scenes; its temporal split
provides consecutive frames, but without instance identities across them.
\textbf{OoDIS}~\cite{OoODis} re-annotates Fishyscapes and SMIYC at instance
level, and \textbf{PANIC}~\cite{sodano2024arxiv} extends this to open-world
panoptic segmentation.

A smaller group treats OoD perception as a temporal problem.
\textbf{Street Obstacle Sequences (SOS)}, \textbf{Wuppertal Obstacle Sequences (WOS)}    and \textbf{CARLA-WildLife
(CWL)}~\cite{SOSCWL} are among the earliest benchmarks for OoD tracking: SOS and WOS
record a vehicle approaching an object placed on the street, restricted to the
drivable area, and CWL provides a synthetic counterpart. A synthetic benchmark
by \citet{tian2024latency} introduces latency-aware streaming metrics
and a temporal consistency metric, arguing that frame-wise evaluation ignores
the time a method needs to react, though it evaluates pixel-wise throughout and
withholds no test split. \textbf{AsRO}~\cite{rai2025road} is curated from
Apolloscape~\cite{huang2019apolloscape} and provides by far the longest
real-world sequences.
A related similar line of work studies video anomaly detection~\cite{ramachandra2020street},
where anomalous events are defined by appearance or motion deviations rather
than by object identity.
\subsection{OoD Benchmarks with LiDAR Data}
    Benchmarks that move beyond the camera remain rare, and even fewer annotate
    both modalities. 
\textbf{LidarSOD}~\cite{singh2020lidar} releases point clouds
alongside the images, but uses them only to supply confidence maps to a monocular network; annotation is pixel-wise on the camera, into road, off-road and obstacle.
\textbf{AnoVox}~\cite{bogdoll2024anovox} and \textbf{SDAC}~\cite{gong2024sdac} label both modalities, but inside a simulation, where cross-modal correspondence follows from the renderer rather than from annotation. 
\textbf{Spotting the Unexpected (STU)}~\cite{nekrasov2025stu} is the only prior real-world benchmark for 3D OoD segmentation, combining naturally encountered anomalies with deliberately placed objects. 
It labels the point cloud alone as inlier, outlier or ignored under the SemanticKITTI taxonomy~\cite{behley2019iccv}, and evaluates single scans. 

KnUT instead annotates OoD instances in both the image and the point cloud, and evaluates their association over time. 
It is also recorded in live traffic, whereas STU halts recording when a vehicle approaches, so its scenes contain no surrounding road users. 
We use a sparser LiDAR, creflecting lower-cost platforms, and treat the resulting difficulty as a benchmark property rather than a limitation.
Altogether, KnUT is, to the best of our knowledge, the first real-world benchmark to jointly evaluate pixel-wise OoD detection, point-wise OoD detection and OoD tracking on the same sequences.

\section{KnUT: Knowing Unknown Things}
We present \textbf{Kn}owing \textbf{U}nknown \textbf{T}hings (KnUT), a real-world multi-modal benchmark for OoD detection and OoD tracking across diverse urban scenarios under varying lighting conditions.  KnUT provides synchronized camera and LiDAR data recorded from a cargo bike navigating urban traffic, enabling evaluation in both 2D image space and 3D point cloud space. In this section we give an overview of the dataset, its recording and the annotation process. We further introduce new scenarios.
We publish our code \url{https://github.com/NGrabow/Knowing_Unknown_Things} and provide a Leaderboard \url{https://knut.math.tu-berlin.de/}. 

\subsection{Sensor Setup}
\label{ch:sensorsteupanddatacollection}
\begin{figure*}[h]
    \centering
    \begin{subfigure}[t]{0.32\textwidth}
            \includegraphics[width=\textwidth]{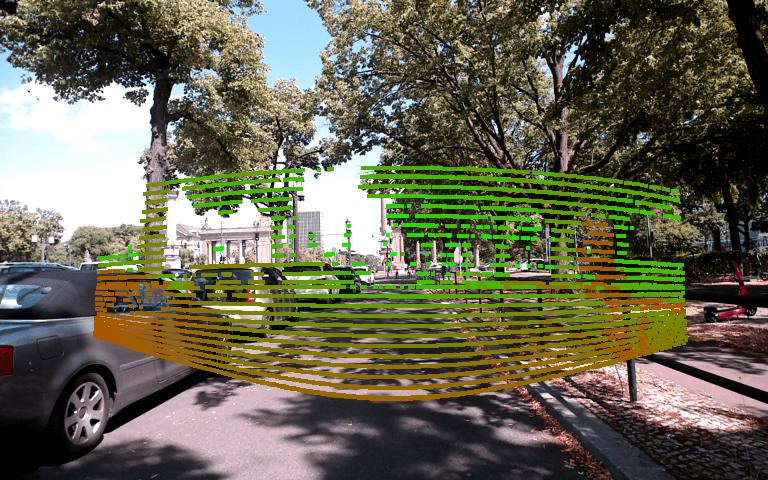}
            \caption{Camera-LiDAR overlay}
        \label{fig:lidarimageoverlay}
    \end{subfigure}
    \hfill
    \begin{subfigure}[t]{0.32\textwidth}
        \includegraphics[width=0.9\textwidth]{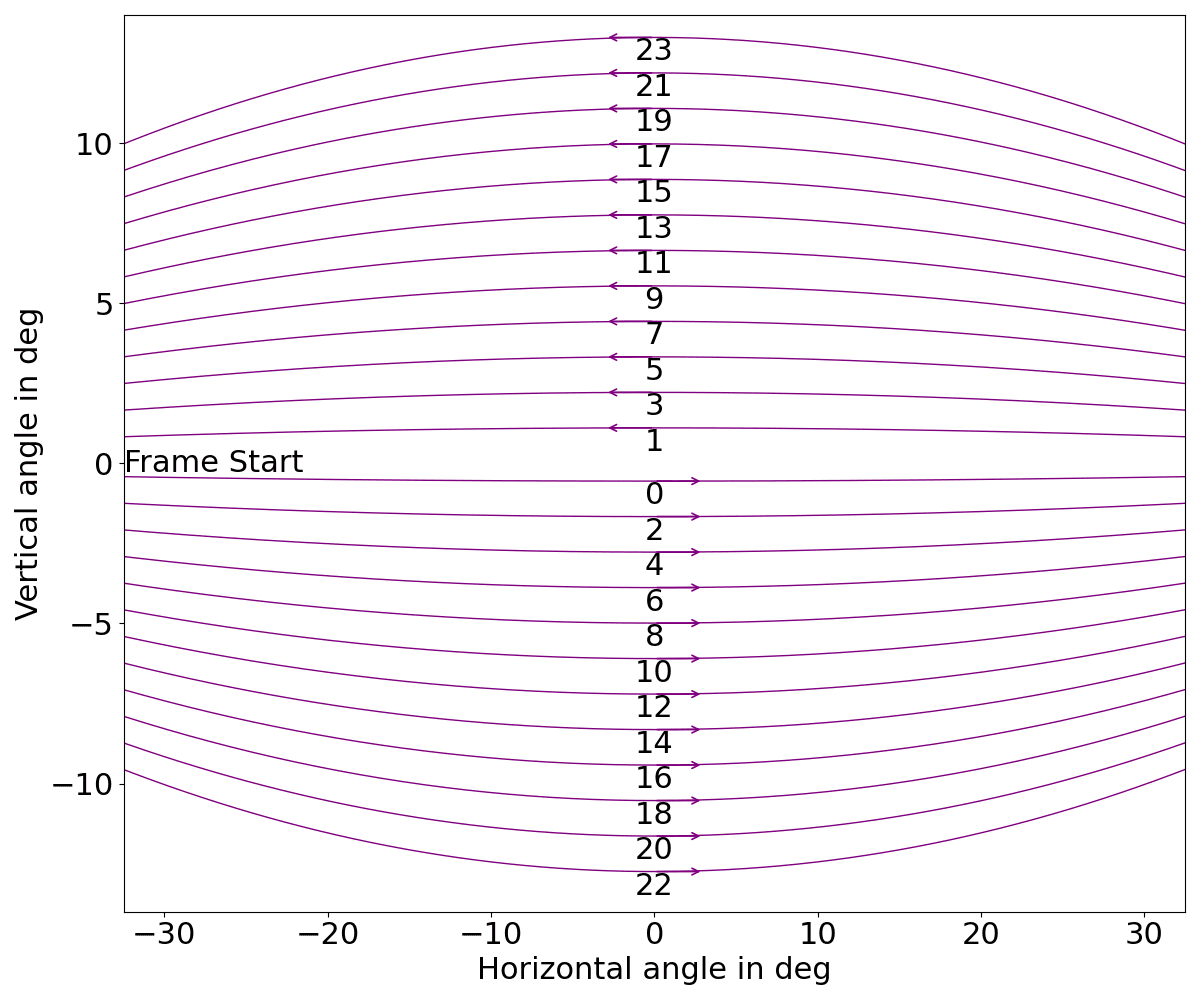}
        \caption{Scan lines for LiDAR}
         \label{fig:scanline}
    \end{subfigure}
    \hfill
    \begin{subfigure}[t]{0.32\textwidth}
        \includegraphics[width=\textwidth]{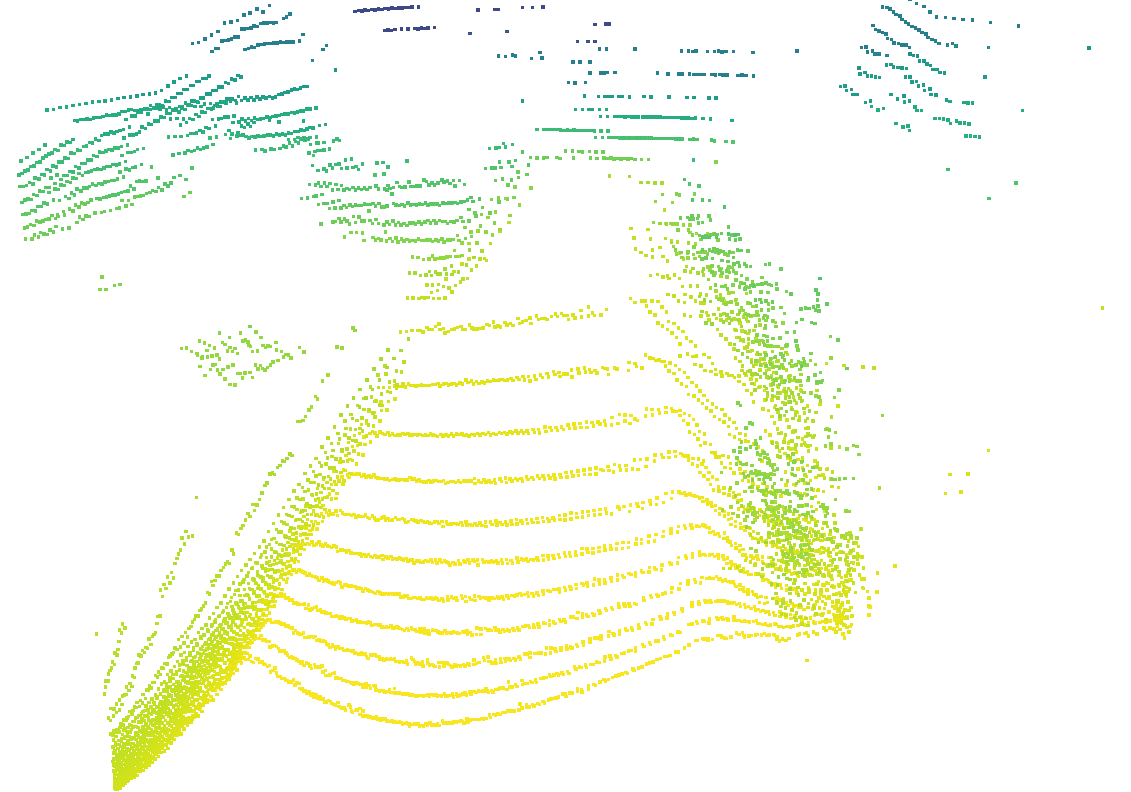}
        \caption{Point Cloud of LiDAR data}
         \label{fig:lidarlines}
    \end{subfigure}
    \caption{LiDAR information. The LiDAR FOV (a) is smaller as the one for images, such that the whole LiDAR point cloud fits in the image. The scan line recording (b) show that 24 lines are used for up and 24 lines for downward resulting in 48 lines in total. The scan lines (c) are combined from upward- and downward facing resulting in two lines next to each other. The point cloud is matching with the image of (a).}
    \label{fig:lidarinformation }
\end{figure*}

We use two sensors for data collection: an OAK-D LR Luxonis camera~\cite{luxonisokdlr}, which provides RGB and stereo depth images, and a Blickfeld Cube 1 Outdoor LiDAR~\cite{blickfeldcube}. 
For reproducibility, we provide the dimensions and distances of the cargo box and the sensor setup in the Appendix in \cref{fig:technicaldrawing}.
The cargo bike allows for recording typical urban driving scenes at speeds up to $20$ km/h.  
The modular sensor setup on the cargo bike allows for quick, flexible deployment and recording across a wide variety of locations. We can go beyond traditional AD for vehicles and, for example, also provide OoD data for robots.
The camera has horizontal and vertical fields of view of \(80^\circ\) and \(64^\circ\), respectively; the corresponding LiDAR fields of view are \(65^\circ\) and \(28^\circ\). The LiDAR field of view therefore lies within the camera image, as illustrated in \cref{fig:lidarimageoverlay}.
The camera records RGB and stereo images at $786\times480$ pixels and $30$ Hz, while the LiDAR records at $11.14$ Hz.
The LiDAR configuration can be manually adjusted and was set to achieve the highest possible frame rate while maintaining a sufficiently wide FOV. 
This configuration results in $48$ scan lines with an angular spacing of $0.4^\circ$. The scan lines are drawn in \cref{fig:scanline}. We combine the upward- and downward-facing scan lines, showing in \cref{fig:lidarlines}, resulting in pairs of scan lines with a small distance between them, followed by a larger gap to the next pair.
Both sensors are integrated using ROS Noetic~\cite{ros} and are synchronized with a time difference of at most $20$ ms. The recording is already synchronized. We calibrate the sensors using MFCalib~\cite{mfcalib}.

\subsection{Scenarios and Tasks}
\label{ch:tasks}
\begin{figure*}[h]
    \centering
    \begin{subfigure}[t]{0.325\linewidth}
        \centering
        \includegraphics[width=\linewidth]{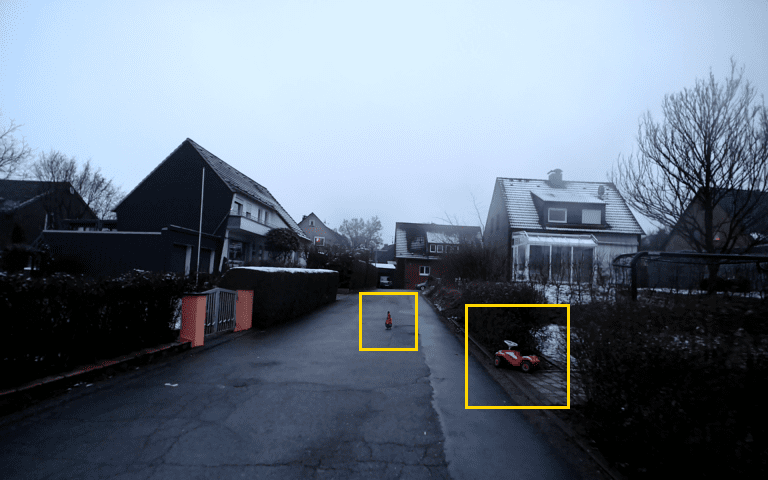}\\[2pt]
        \includegraphics[width=0.485\linewidth]{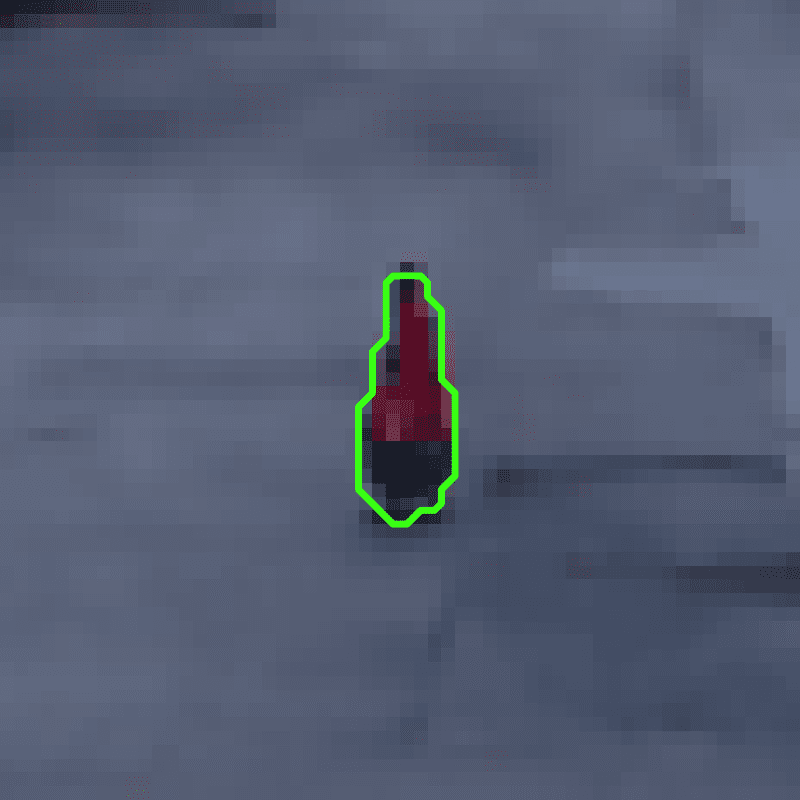}\hfill
        \includegraphics[width=0.485\linewidth]{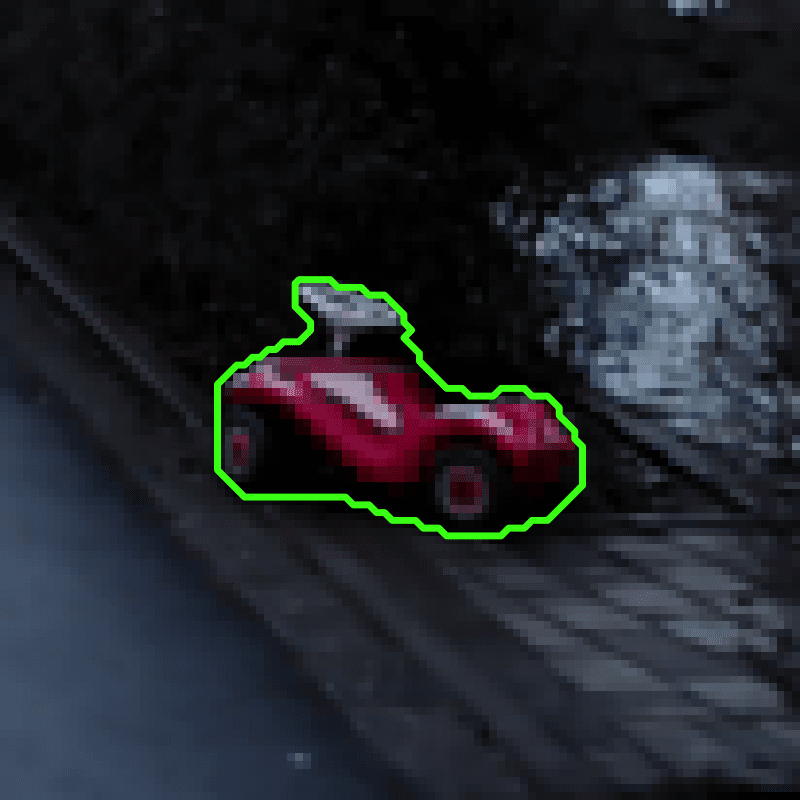}
        \caption{near OoD (classical scenario)}
        \label{fig:scene_a}
    \end{subfigure}
    \hfill
    \begin{subfigure}[t]{0.325\linewidth}
        \centering
        \includegraphics[width=\linewidth]{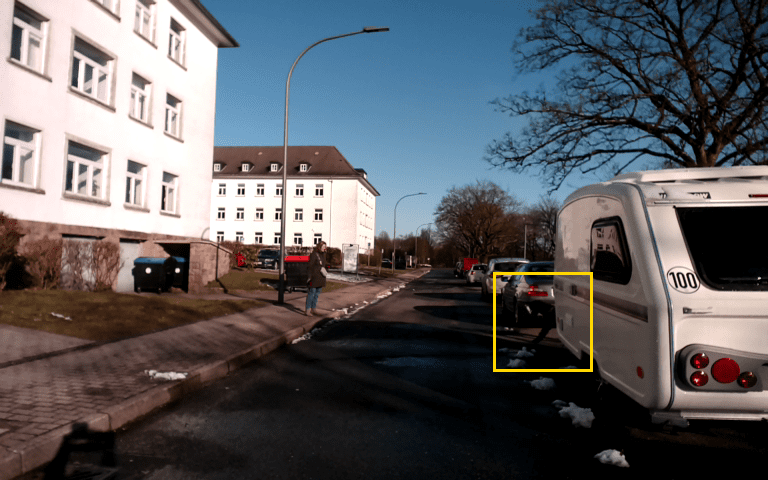}\\[2pt]
        \includegraphics[width=0.485\linewidth]{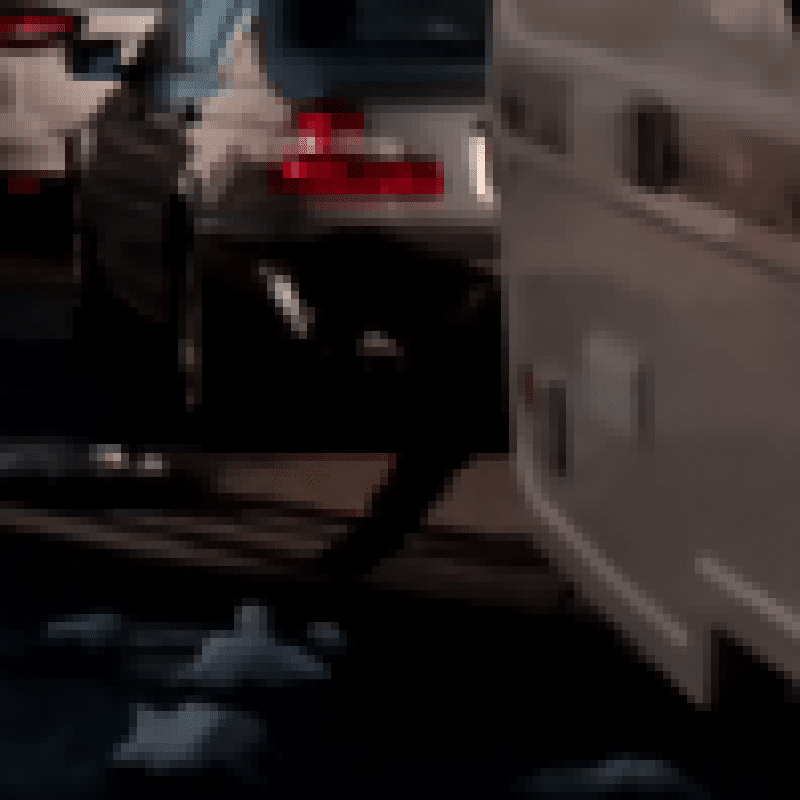}\hfill
        \includegraphics[width=0.485\linewidth]{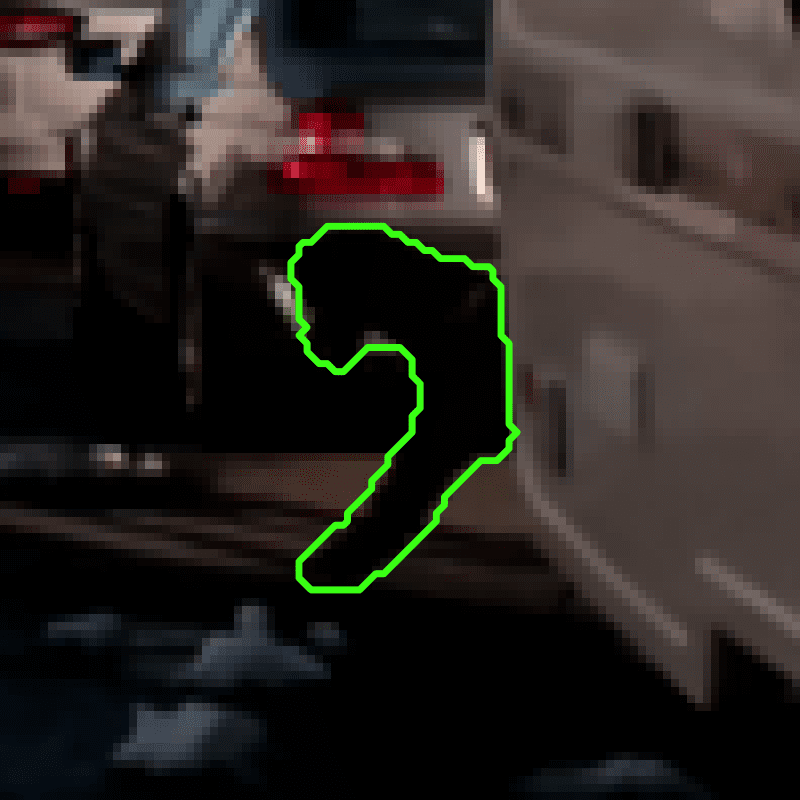}
        \caption{bad lighting \& occluded OoD}
        \label{fig:scene_b}
    \end{subfigure}
    \hfill
    \begin{subfigure}[t]{0.325\linewidth}
        \centering
        \includegraphics[width=\linewidth]{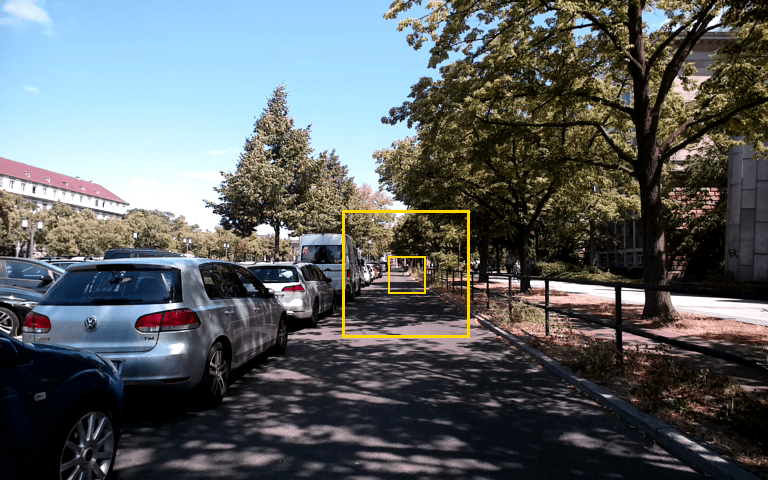}\\[2pt]
        \includegraphics[width=0.485\linewidth]{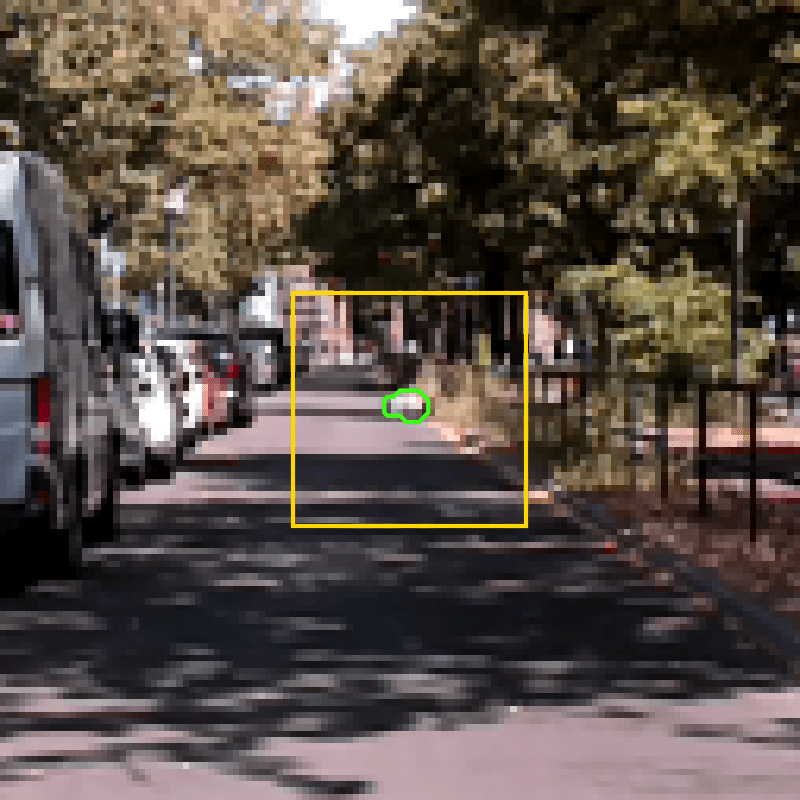}\hfill
        \includegraphics[width=0.485\linewidth]{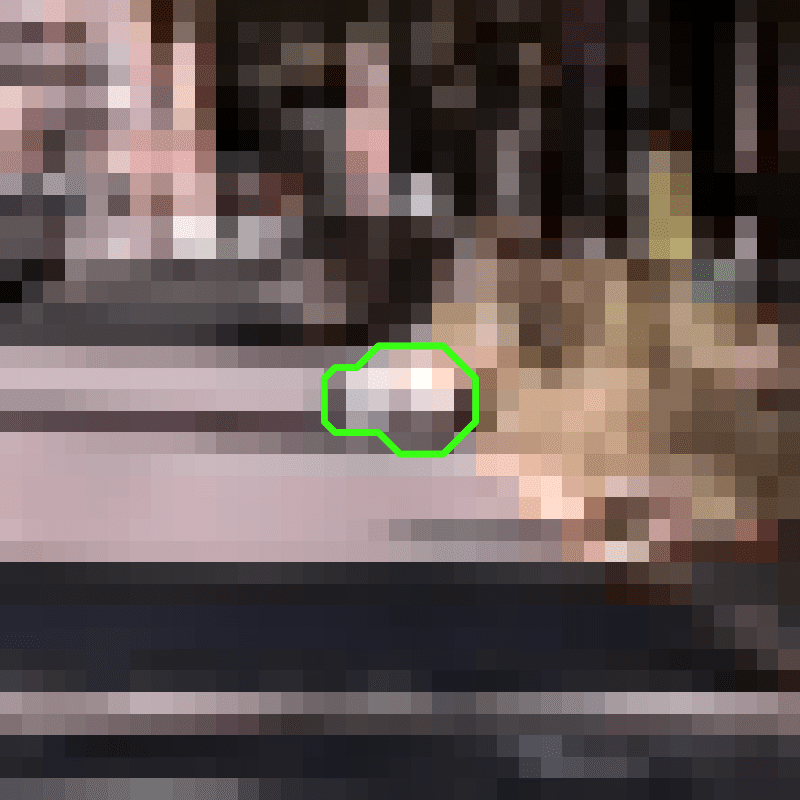}
        \caption{distant OoD (remote sensing)}
        \label{fig:scene_c}
    \end{subfigure}
    \caption{Added complexity for the OoD detection task in KnUT. (a) Similar to existing classical OoD datasets, KnUT contains scenes where objects are fully visible and appear at near distance. (b) Additionally, there are diverse lighting conditions, and OoD objects can overlap with other objects. (c) Also, in KnUT, OoD objects can appear at distances of up to 200m, where they are barely visible.}
    \label{fig:example_oodtasks}
\end{figure*}

KnUT includes complex scenarios. In existing OoD segmentation datasets like SMIYC~\cite{chan2021segmentmeifyoucan}, most OoD objects are clearly visible and non-overlapping. KnUT includes scenes with occlusion and distant, barely visible objects (also called remote sensing), which make detection and localization more difficult.
Examples for these scenarios are shown in \cref{fig:example_oodtasks}.
For all three scenarios, we provide three different types of tasks: OoD segmentation, OoD tracking and a new task called \emph{early-recognition}. 
Early-recognition measures the initial frame in which an object is detected relative to the ground truth. For LiDAR, it additionally measures the distance at which the object is detected. From a safety-critical perspective, it is important not only to detect an object, but to detect it as early as possible, in order to react as fast as possible.

\subsection{Recording KnUT}

To obtain a diverse set of environments, recordings were conducted on $18$ different roads with varying terrain, mainly asphalt and paving stones. The roads range from parking places to frequently used roads. Therefore, the road texture range from cobblestones, patched and repaired asphalt to clear asphalt. Additionally, also the environment surround of the roads ranges from vegetation, or buildings to frequently parked vehicle in a busy environment with lots of cars and vehicles. We provide a selection of roads and surrounding in \cref{fig:roadsurroundings}. 
Most captured scenes include parked vehicles on at least one side of the street, 
which allows for capturing realistic and potentially hazardous scenarios, 
e.g., a ball rolling onto the street from behind a parked vehicle.

The recordings cover different OoD situations, including remote sensing, occlusion, and classical OoD scenarios, exemplarly shown in \cref{fig:example_oodtasks}. 

The recordings were performed during daytime, 
under varying lighting and cloud coverage, as well as on dry and snowy roads. Different lighting condition occur due to sunny or cloudy weather as well as shadows, ranging from building to movable shadows from vegetation. We show a collection of different lighting condition in \cref{fig:lightningcondition}.
In total, $27$ different OoD objects were used for the recordings. 
These objects can be divided into two categories. 
The first category contains objects that can appear in urban street environments but are typically not included in in-distribution road scene datasets such as Cityscapes~\cite{Cordts2016Cityscapes} or SemanticKITTI~\cite{behley2019iccv}. 
Examples include animals, outdoor toys, or garden equipment. 
The second category contains objects that are typically found indoors, such as furniture and office equipment. 
The validation set provides $9$ different OoD-categories, namely: Garden gnome, Bobby car, dog, stuffed animal, banner, gaming seat, air mattress, seat, and toolbox. 
 
Individual recorded sequences range from $2$ seconds to $>1$ minute and can contain multiple OoD scenarios.
During post-processing, these recordings are split into final sequences, each corresponding to a single OoD scenario.

\subsection{Data Anonymization}

After recording, we anonymize the image data by replacing faces and blurring license plates. We use YOLO11~\cite{yolo11_ultralytics} to detect and track pedestrians and their faces. The detected faces are replaced using InsightFace~\cite{ren2023pbidr,guo2021sample,gecer2021ostec,an_2022_pfc_cvpr,an_2021_pfc_iccvw,deng2020subcenter,Deng2020CVPR,guo2018stacked,deng2018menpo,deng2018arcface} and faces from the public CelebA dataset~\cite{liu2015faceattributes}. License plates are detected using SAM3~\cite{carion2025sam3segmentconcepts} and anonymized using Gaussian blurring. 
LiDAR data do not contain personally identifiable information and therefore do not require anonymization. 

\subsection{Labeling Pipeline}
\label{ch:labeling}
\begin{figure}
\resizebox{\columnwidth}{!}{
\includegraphics[width = \columnwidth]{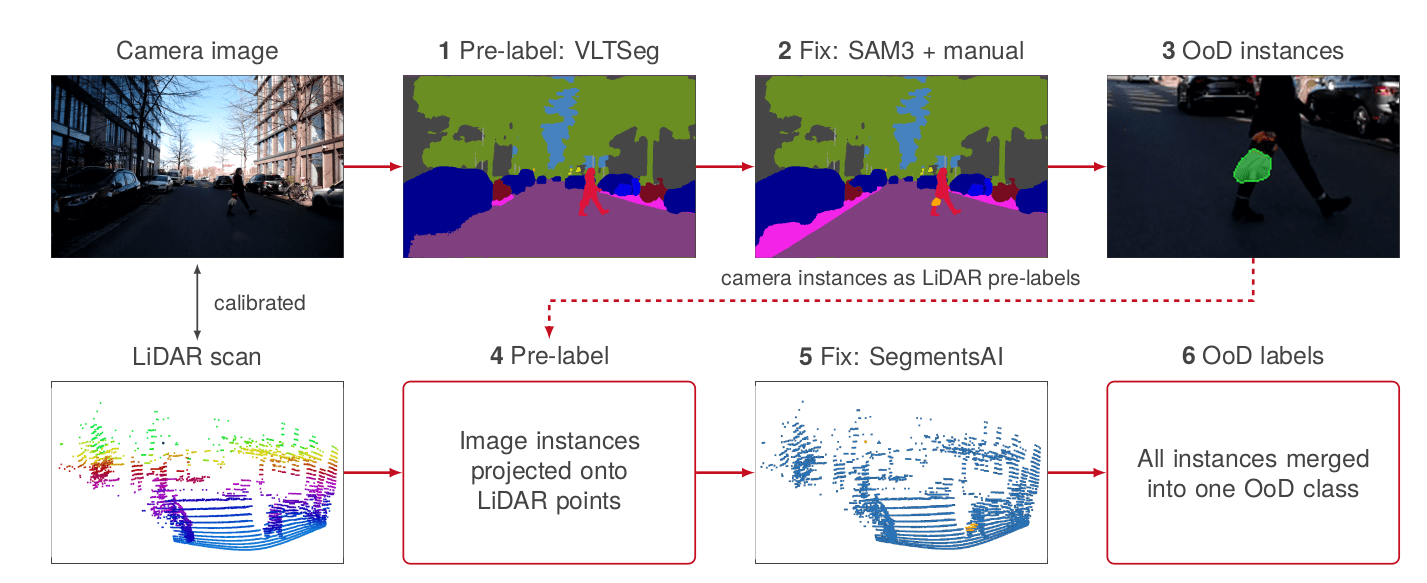}}

\caption{Labeling pipeline for Image and LiDAR data. Raw images are pre-labeled by VLTSeg\citep{huemmer2024accv}. Wrong segments or OoD objects are re-annotated by SAM3~\citep{carion2025sam3segmentconcepts}. If SAM3 already shows good results, OoD segments are removed onside their shaped by artifacts from VLTSeg. If SAM3 produces errors, or did not detect all segments, manual labeling by ~\citep{labelme} is needed. After removing artifacts semantic annotations and instance annotations for OoD objects for Image data are finished. The instance annotations serves as an input for LiDAR data. Those instance as re-labeled manually by SegmentsAI~\citep{segmentsai}. For OoD semantic annotation all instances get the same class. }
\label{fig:Labeling pipeline}
\end{figure}

We annotate the images using both semantic and instance segmentation. The annotation process, shown in \cref{fig:Labeling pipeline}, is split into four steps: (1) pre-labeling images, (2) rectification of pre-labeling images in semantic segmentation and OoD instance annotation, (3) label LiDAR with instance annotation, and (4) map instance annotations to OoD annotations for LiDAR.
For the pre-labeling VLTSeg~\cite{huemmer2024accv} is used. 
We obtain a semantic segmentation of the KnUT images in the $19$-class Cityscapes taxonomy.
Misclassifications are re-annotated in the six most important category groups: road, sidewalk, terrain, bicycles, persons (+ pedestrian, rider) and vehicles (+ car, truck, caravan, bus, motorcycle). 
To replace those misclassifications we use  SAM3~\cite{carion2025sam3segmentconcepts} and in failure cases Labelme~\cite{labelme} as a manual annotation tool. 
 
For instance segmentation of the OoD objects, we also use SAM3 or manual labeling backup. 
SAM3 also provides tracking capabilities, which helps to maintain consistent instance identities across frames. SAM3 provides the segmentation of objects only, without mapping it directly to a given class. Therefore we build a mapping between the segmentation and the label.
OoD objects can be distinguished by their individually assigned object IDs.
Objects that are physically fixed together and form a single object, such as a stack of boxes, are annotated as one instance. 
Since the VLTSeg pre-annotations are not designed to represent OoD objects, they can contain incorrect regions around the OoD objects. 
We therefore apply a manually post-processing step, that detects manually implausible class labels surrounding an OoD object and automatically reassigns these regions to the appropriate class. 
This removes artifacts from the final instance annotations. 
After annotating the images, the labels were used as a pre-annotation for LiDAR data. 
Specifically we used the pre-annotations of the OoD objects, identify OoD instances
with camera pixels to obtain an initial location of the OoD instances inside the LiDAR point cloud. To correct the asynchronization map error, we apply SegmentsAI~\cite{segmentsai} to manually re-label the objects in a third step. 
The last step contains the mapping of the instance LiDAR segmentation to OoD segmentation.
The labeling for both types of data were reviewed for a second time to verify that the labels contain no errors. 
A detailed description of the annotation pipeline is provided in Appendix~\cref{sec:appendixlabeling}.

\subsection{Dataset Statistics}
\begin{figure*}[h]
    \centering
        \begin{subfigure}[t]{0.32\textwidth}
        \includegraphics[width=1.045\textwidth, trim={3cm 2cm 2cm 3cm}, clip]{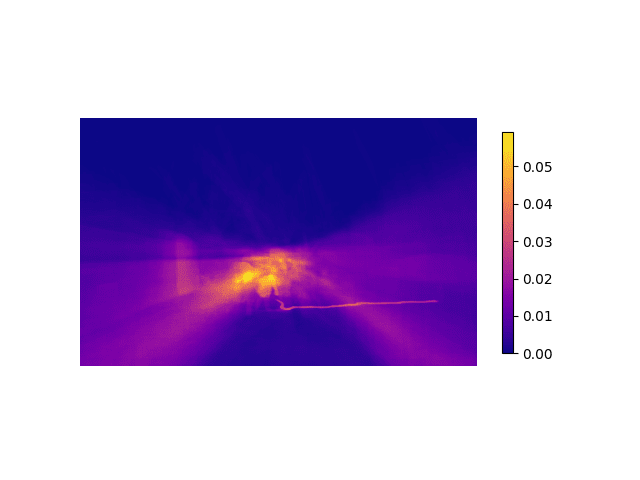}
        \caption{Distribution of OoD objects in the scenarios for image data.}
        \label{fig:distributionoodobjects}
    \end{subfigure}
    \hfill
    \begin{subfigure}[t]{0.32\textwidth}
        \includegraphics[width=\textwidth]{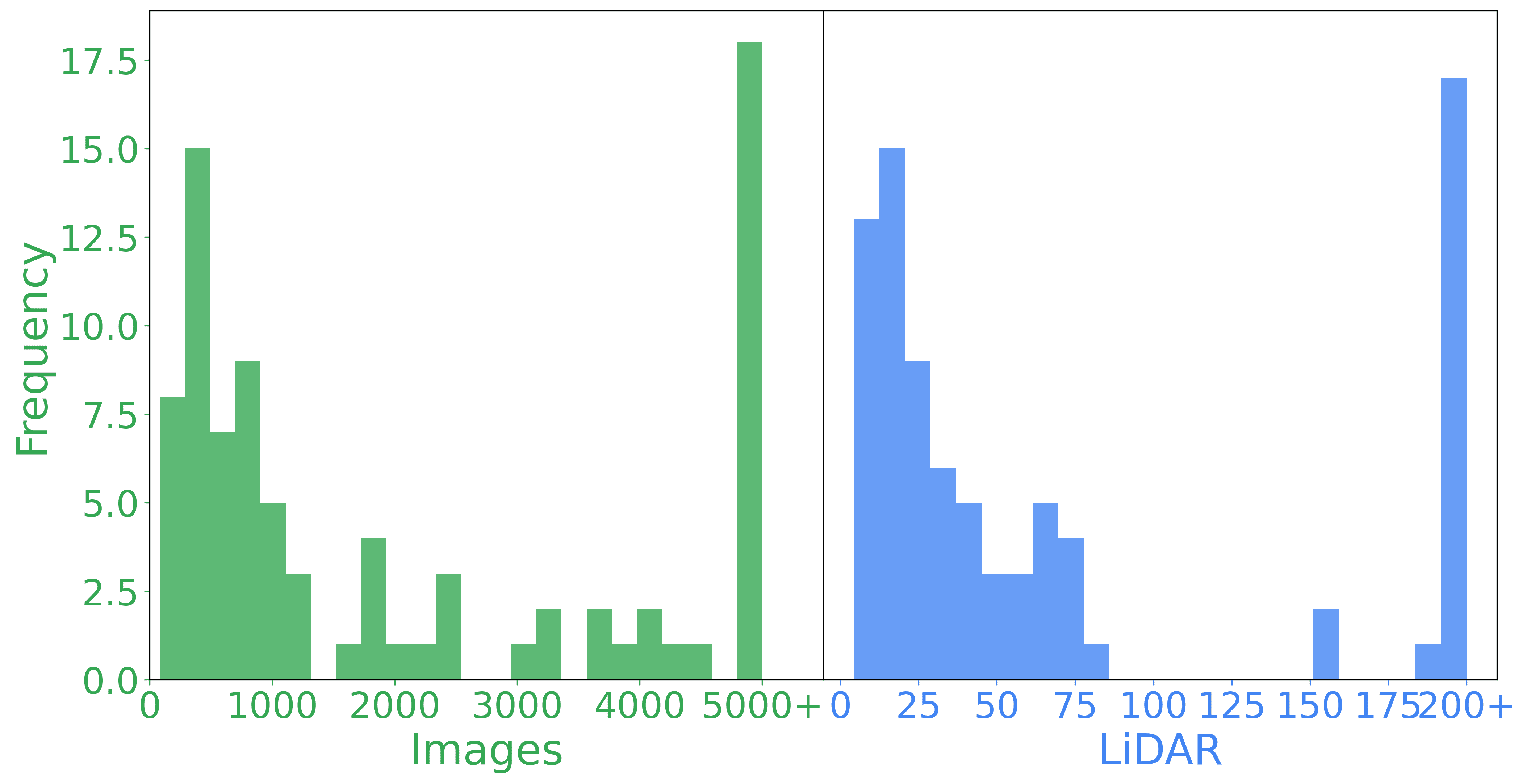}
        \caption{Average size of all OoD objects over all scenarios.}
        \label{fig:avgsize}
    \end{subfigure}
    \hfill
    \begin{subfigure}[t]{0.32\textwidth}
        \includegraphics[width=\textwidth]{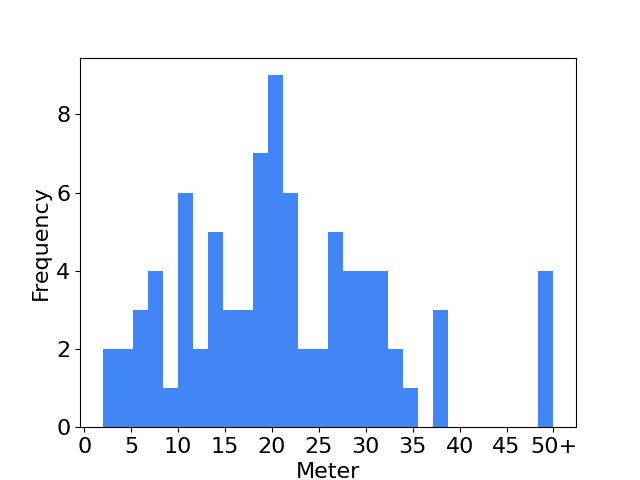}
        \caption{Maximal distance in meters of all OoD objects over all scenarios.}
        \label{fig:avgdist}
    \end{subfigure}

    \caption{Data statistic for LiDAR and image data. For image data the counting is in pixel, while for LiDAR data it is in points. The distribution is given for the image data, while the distance data are measured with the LiDAR. }
    \label{fig:datastatistics}
\end{figure*}

KnUT contains a validation and a test set with LiDAR and camera data. 
The test data contains $7,\!337$ frames in $71$ sequences and the validation data $1,\!799$ frames in $14$ sequences. The test set will be kept private to ensure a consistent and fair evaluation for all participants.
The leaderboard can be found at \url{https://knut.math.tu-berlin.de/}. 
The validation set can be downloaded from \url{https://doi.org/10.5281/zenodo.25238248}. 
We provide some examples of our KnUT dataset with annotations in Appendix~\cref{app:vis_val_data}.  
KnUT contains sequences of a length between $22$ and $332$ frames. Furthermore, the OoD objects cover $0.735\%$ of all pixels and $1.598\%$ of all LiDAR point clouds. The amount of OoD instances per clip ranges from one to seven.

\Cref{fig:distributionoodobjects}
shows the distribution of the OoD objects over all data. 
The shift to the left is due to the position of the camera and LiDAR which is not exactly in the middle of the recording vehicle and the placement of the obstacles. 
The size of the objects differs on the one hand due to the object itself and on the other hand due to the distance to the object. 
The average object size is $1,\!791$ pixels. 
The OoD objects contain a size up to $49,\!703$ pixels which is around $12\%$ of the whole frame.  
A distribution for images and LiDAR data are shown in \cref{fig:avgsize}. 
Most objects are relatively small, however there are a few large outliers, such that the distribution is bounded for the size. 
Furthermore, in \cref{fig:avgdist} we show the maximal distance over all OoD objects over all scenarios. The greatest distance is $200$ meters. Additional, we provide in Appendix \cref{fig:size_dist} a size-distance ratio overview, showing that the size reduce with the distance.
\section{Evaluation Metrics}
\label{ch:metrics}
We evaluate OoD perception on KnUT along two axes: frame-wise detection and temporal instance tracking which we extend with metrics for how early and how far away each instance is first recognized.

\subsection{OoD Detection Metrics}
For comparability with existing OoD segmentation benchmarks, we follow the evaluation protocol of ISSU~\cite{laskar2025datasetsemanticsegmentationpresence}, which builds on the SegmentMeIfYouCan (SMIYC) benchmark~\cite{chan2021segmentmeifyoucan}.
At pixel level, OoD detection is a binary classification problem over all pixels, in-distribution against out-of-distribution. Since OoD pixels are heavily underrepresented, receiver-operating-characteristic metrics are uninformative under this imbalance. We therefore use Average Precision (AP) as the primary ranking metric.
As complementary metrics, we report the False Positive Rate at $95\%$ recall ($\mathrm{FPR}_{95}$), since false positives in the high-recall regime matter for safety-critical applications, and the True Positive Rate at $5\%$ false positive rate ($\mathrm{TPR}_{5}$), which measures detection under a strict false-positive budget.
At component level, we evaluate individual OoD segments.
The adjusted segment-wise Intersection-over-Union (sIoU) measures how well a ground-truth segment is covered by predictions, the Positive Predictive Value (PPV) how well predicted segments match any ground-truth OoD region, and the component-wise $F_1$-score aggregates true positives, false positives, and false negatives.
We report each averaged over thresholds $\{0.25, 0.30, \ldots, 0.75\}$, denoted $\overline{\mathrm{sIoU}}$, $\overline{\mathrm{PPV}}$, and $\overline{F_1}$.
For LiDAR, we report detection metrics at both point and object level.
At point level, recall denotes the fraction of ground-truth OoD points correctly identified, and precision (denoted as $\mathrm{tp/pp}$) the fraction of correctly identified OoD points among all points predicted as OoD.
At object level, we use sIoU to quantify the overlap between predicted and ground-truth OoD objects.

\subsection{OoD Instance Tracking Metrics}

We evaluate the temporal consistency of predicted tracks using the multiple-object-tracking metrics MOTA (accuracy) and MOTP (precision) \cite{Bernardin2018}.
MOTA summarizes false positives, false negatives, and identity switches relative to the total number of ground-truth objects across the sequence.
MOTP measures localization accuracy as the average distance between the geometric centers of matched predicted and ground-truth objects.
We additionally report the proportions of mostly tracked (MT), partially tracked (PT), and mostly lost (ML) objects, where an object is mostly tracked if recovered in at least $80\%$ of its frames, mostly lost if recovered in fewer than $20\%$, and partially tracked otherwise.

\subsection{Early-recognition metrics}

Standard detection and tracking metrics measure whether an OoD instance is recognized, but not how early or from what distance.
In safety-critical settings such as autonomous driving, early recognition of an approaching unknown is as important as eventual detection.
We therefore introduce two metrics that quantify the timeliness of OoD recognition along a sequence.
\textbf{First view (FV)} measures how early an instance is first detected, defined as \begin{equation}\mathrm{FV} = 1 - \frac{i - N_0}{N_f - N_0}\end{equation} where $N_0$ and $N_f$ are the first and last frame, respectively in which the instance is visible and $i$ is the frame of first prediction.
An instance counts as predicted once its IoU with the ground-truth exceeds $50\%$.
\textbf{Highest distance (HD)} measures how far away an instance is first recognized, defined as \begin{equation}\mathrm{HD} = \frac{d - D_f}{D_0 - D_f}\end{equation} where $D_0$ and $D_f$ are the minimum instance distances in the first and last visible frames and $d$ is the distance at first prediction.
We measure $d$ over the intersection of prediction and ground-truth, taking the minimum distance among those points, and assume distance decreases over time. Where it does not, we swap $D_0$ and $D_f$.
Since distance is available only in 3D, we report HD for LiDAR alone.
Both metrics are bounded in $[-1,1]$, with higher values indicating earlier recognition, and we penalize an instance that is never detected with $-1$.
For both, we distinguish small, middle, and large instances by the terciles of the validation split, averaged over each sequence.

\section{Experiments}

We benchmark existing OoD methods on KnUT to establish reproducible creference points and to characterize the difficulty of the benchmark. We organize baselines by sensor modality, and evaluate each on the detection and tracking tasks.

\subsection{Baseline Methods}
\label{sec:baselinemethods}

We evaluate three methods introduced on SMIYC, each representing a different source of OoD signal: uncertainty estimation, outlier exposure, and image resynthesis.
\textbf{Maximum Softmax Probability}~\cite{hendrycks2017baseline} derives a pixel-wise anomaly score from the confidence of a closed-set Cityscapes classifier \cite{Cordts2016Cityscapes}, without additional training or auxiliary data.
\textbf{Entropy Maximization}~\cite{chan2021entropy} fine-tunes the segmentation network to produce high-entropy predictions on auxiliary OoD data sampled from COCO~\cite{lin2014microsoft}.
\textbf{SynBoost}~\cite{dibiase2021synboost} resynthesizes an image from the predicted segmentation and flags high-discrepancy regions, combining the resynthesis signal with uncertainty scores.
All three are built on a DeepLabv3+ backbone \cite{Chen_2018_ECCV}.
We additionally include \textbf{UNO}~\cite{Delić_2024_BMVC}, which combines per-pixel uncertainty with a mask-level negative-objectness signal from Mask2Former \cite{cheng2022mask2former} and ranks among the strongest methods on the SMIYC leaderboard.
We include the SMIYC baselines to test whether they transfer to KnUT, and UNO to test whether a method close to saturating SMIYC still faces substantial headroom in our setting.

For LiDAR, we evaluate \textbf{RbA}~\cite{nayal2023rbasegmentingunknownregions}, \textbf{Maximum Softmax Probability}~\cite{hendrycks2017baseline}, and a naive entropy baseline computing the entropy from softmax values. The Maximum Softmax Probability is transferred directly from the camera setting to 3D.
All three build on a Mask4Former3D backbone \cite{yilmaz24mask4former}.
We follow the protocol of \citet{nekrasov2025stu} but replace their baselines, retaining only RbA.
RbA treats each class-wise prediction as an independent binary classifier and assigns outliers to an additional class that captures objects fitting none of the known classes.

For both modalities, we adopt a lightweight, training-free tracking heuristic \cite{Maag_9288274} that maps predicted OoD segments across consecutive frames by spatial proximity and segment overlap.
For LiDAR, we cluster points using DBSCAN~\cite{dbscan} and adapt the matching from 2D to 3D.
We release all baseline code in \url{https://github.com/NGrabow/Knowing_Unknown_Things}.

\subsection{Numerical Results}
\begin{table*}[htb]
    \centering
        \caption{Benchmark results on the camera data of KnUT.}
       \footnotesize
\setlength{\tabcolsep}{1.8pt}
    \begin{tabular}{c|c|c c c|c c c|c c c c c|c c c c}
    \toprule
    \multirow{3}{*}{\rotatebox{90}{Split}}& & \multicolumn{6}{c|}{Pixel-level OoD detection} & \multicolumn{5}{c|}{OoD instance tracking} & \multicolumn{4}{c}{Early-recognition}\\ \cmidrule{3-17}
    & Method & $\mathrm{FPR}_{95}$$\downarrow$& $\mathrm{TPR}_{5}$$\uparrow$& AP$\,\uparrow$ &   $\overline{\textrm{F}_1}$$\uparrow$ & $\overline{\textrm{sIoU}}$$\uparrow$ & $\overline{\textrm{PPV}}$$\uparrow$ & MOTP$\,\downarrow$ & MOTA$\,\uparrow$ & MT & PT & ML &$\overline{\mathrm{FV}}$$\,\uparrow$& hFV & miFV & sFV  \\ \midrule
     \multirow{4}{*}{\rotatebox{90}{Validation}} & Max. entropy &    $24.49$   &  $73.61$  & $\;\;9.45$    & $\;\;6.46$   & $22.24$  &  $12.37$  &  $16.72$   & $\;\,-4.71$    & $7$   &$6$     &$5$    &  $-0.11$   & $\;\;\,0.80$&  $\;\;\,0.06$   &$-0.54$      \\
     & Max. softmax&    $49.74$     & $27.31$  & $\;\;2.43$     & $\;\;0.90$   &$\;\,1.10$     & $\;\,4.29$   & $32.37$   & $-35.88$  & $12$   &$4$    &$2$  & $-0.62$  & $-0.05$  & $-1.00$    & $-0.69$     \\
     & SynBoost&      $35.58$    & $66.63$  & $\;\;7.84$  &$\;\;5.80$   & $44.38$     &$\;\,5.31$   &  $18.78$     & $-14.72$  &$11$   &$7$     & $0$ &  $\;\;\,0.67$   &$\;\;\,0.95$  & $\;\;\,0.91$   &  $\;\;\,0.46$     \\
     & UNO &     $\;\;3.35$  & $96.30$  & $75.47$     &  $47.44$   & $54.02$     & $40.11$   & $\;\,2.57$ & $\;\,\;\;0.21$ & $3$ & $8$ & $7$ & $\;\;\,0.14$ & $\;\;\,0.29$ & $\;\;\,0.41$ & $-0.03$  \\
     \midrule
     \multirow{4}{*}{\rotatebox{90}{Test}} & Max. entropy  &  $52.06$     & $68.14$ & $19.15$     & $6.87$    & $16.27$      & $12.72$    &  $29.14$   &  $-3.34$   & $24$   & $65$     & $34$    &  $-0.20$   & $0.38$     & $-0.30$    & $-0.42$   \\
     & Max. softmax&   $44.64$      & $36.87$   & $7.77$      &$0.93$    &$8.59$     &$41.67$  &  $41.67$  &  $-23.23$ & $74$   & $37$   &  $12$  & $-0.67$  & $-0.39$  & $-0.73$    & $-0.75$     \\
     & SynBoost &     $39.54$     &$64.81$         & $19.95$      &$6.16$   & $23.96$     & $10.85$  &  $22.46$     & $-8.31$  & $78$  & $35$    & $10$  &  $0.10$   & $0.38$ &  $0.10$  &    $-0.05$ \\
     & UNO &  $8.02$   & $94.16$  & $80.61$     & $50.87$    & $50.35$     & $48.17$   & $7.11$ & $0.35$ & $24$ & $47$ & $52$  & $0.03$ & $0.06$ & $0.09$ & $-0.06$ \\
     \bottomrule
    \end{tabular}

    \label{tab:imgval}
\end{table*}

\begin{table*}
    \centering
        \caption{Benchmark results on the LiDAR data of KnUT.}
    \footnotesize
    \setlength{\tabcolsep}{2pt}
    \begin{tabular}{c|c|c c|c|cccc|c c c c|c c c c}
    \toprule
     \multirow{3}{*}{\rotatebox{90}{Split}}& & \multicolumn{3}{c|}{Point-level OoD detection} & \multicolumn{4}{c|}{OoD instance tracking} & \multicolumn{8}{c}{Early-recognition}\\ \cmidrule{3-17}
        & Method & tp/pp $\uparrow$ & recall $\uparrow$ & $\overline{\textrm{sIoU}}$ $\uparrow$ & MOTP $\downarrow$ & MT & PT & ML & $\overline{\mathrm{FV}}$ $\uparrow$ & hFV & miFV & sFV & $\overline{\mathrm{HD}}$ $\uparrow$ & hHD & miHD & sHD \\
        \midrule
        \multirow{3}{*}{\rotatebox{90}{Validation}} & RbA    &   $3.55$  & $88.71$  & $60.63$   &    $182.80$   & $5$ & $12$ & $\;\,1$   &  $0.53$   & $0.92$ & $0.33$   & $\;\;\,0.48$  & $0.59$ & $0.65$  & $\;\;\,0.65$ & $0.28$ \\[1pt]
        & Entropy &    $6.16$ & $48.38$  & $45.27$   &    $201.23$   & $0$& $\;\,8$  & $10$  & $0.06$  & $0.56$ & $0.01$ & $-0.05$  & $0.11$   & $0.43$& $-0.05$    & $0.13$ \\[1pt]
        & Max. softmax & $5.31$  & $42.86$ & $38.24$   & $215.47$   &  $0$  & $\;\,9$   & $\;\,9$  & $0.16$ &$0.51$& $0.10$    &   $\;\;\,0.08$ & $0.25$ & $0.17$ & $\;\;\,0.33$& $0.08$ \\[2pt]
        \midrule
        \multirow{3}{*}{\rotatebox{90}{Test}} & RbA    &    $4.37$  & $82.88$ & $48.90$ &   $264.74$ & $41$ & $74$ & $\;\,6$& $\;\;\,0.23$ & $0.66$ & $0.34$ & $\;\;\,0.03$ & $0.31$   & $0.80$ & $\;\;\,0.18$ &  $0.04$\\
        & Entropy &  $6.46$   & $44.38$  & $30.13$ &   $266.89$ & $\;\,0$ &  $51$   & $70$ &  $-0.02$   & $0.19$  & $0.06$   & $-0.13$& $0.02$& $0.07$  & $\;\;\,0.00$&  $0.00$  \\
        & Max. softmax &  $5.59$ & $40.84$  & $27.32$& $271.89$   & $\;\,1$    & $72$    & $48$ &$\;\;\,0.08$   & $0.24$ & $0.29$& $-0.08$ & $0.14$ & $0.25$ & $\;\;\,0.10$ & $0.09$  \\
        \bottomrule
    \end{tabular}

    \label{tab:lidarval}
\end{table*}
\Cref{tab:imgval} reports baseline performance on the camera data.
UNO detects OoD regions reliably, while the three SMIYC baselines perform poorly, trailing by at least $66$~pp AP.
We attribute this gap to complexity that KnUT introduces and SMIYC does not capture, including heavy occlusion, remote sensing, and dynamic scene interaction.
Notably, even UNO leaves substantial headroom, which indicates that a method close to saturating SMIYC remains far from reliable OoD detection in our setting.
This holds on the test split, where UNO leads detection by roughly $60$~pp AP in comparison th the other baselines, but still reaches an AP of only $80.61$.

Tracking exposes a trade-off between detection quality and track completeness.
UNO tracks most reliably, with the lowest MOTP and the only non-negative MOTA, yet mostly tracks only $3$ of the $18$ objects.
Maximum Softmax and SynBoost invert this, mostly tracking $11$ and $12$ objects but reaching strongly negative MOTA through frequent ID switches and spurious tracks.
The pattern persists on the test split: UNO retains the lowest MOTP and the only positive MOTA, while the best MOTA on either split remains only marginally positive.
We therefore find that OoD tracking on KnUT is essentially unsolved.
For early-recognition, small objects are frequently never detected, yielding negative $\mathrm{sFV}$ for three of the four baselines on validation and for all four on test.
We attribute this to object size, since small objects occupy at most $0.04\%$ of the image and provide little signal for early detection.

\paragraph{KnUT LiDAR data.}

\Cref{tab:lidarval} reports baseline performance on the LiDAR data.
RbA is the strongest baseline, with an $\overline{\mathrm{sIoU}}$ of $60.63$ and a recall of $88.71\%$.
The low $\mathrm{tp/pp}$ ratios across all methods reveal a large gap between predicted-positive and true-positive points.
Tracking fails across all methods: MOTP exceeds $180$ throughout, and only RbA tracks any objects reliably ($5$ of $18$).
For early-recognition, RbA again leads on every metric.
These conclusions carry over to the test split, where RbA remains the strongest detector, tracking again fails for every method with MOTP now above $260$, and RbA continues to lead on early-recognition. 
Qualitative examples are provided in Appendix~\cref{app:vis_baselines}.\\
We further provide an ablation study, regarding different categories, like weather, lightning condition and the cases in the Appendix~\cref{sec:complexity_of_knut}. This ablation study shows the complexity of the KnUT dataset, and introduce where state-of-the-art methods are failing.

\section{Conclusion and Outlook}
We introduce a new multi-modal, sequence-based real-world OoD dataset, called Knowing Unknown Things (KnUT). 
From this results a semantic and instance annotated benchmark, containing $14$ validation sequences and $71$ test sequences. KnUT is recorded in the real world, and contains scenarios such as occlusion or remote sensing scenarios. 
We provide semantic annotations for images and OoD instance masks for both, images and LiDAR data.
Furthermore, the KnUT benchmark involves OoD detection and tracking baselines accompanied by novel early-recognition metrics measuring first detection frame and distance.
For LiDAR data, we include three different standard methods for reference performance. 
For images, our benchmark consists of four different methods, containing top-performing methods from other OoD benchmarks.

We measured poor performance for all included baselines in at least one evaluation attesting the increased complexity of KnUT. 
With KnUT, we reach a new level of real-world OoD data containing a variety of real world scenarios. 
We encourage other researchers to submit their methods and improve the OoD detection and tracking to a new level helping to make autonomous driving safer.
In the future we want to improve end-to-end models to get awareness of those scenarios, which can be tested on our dataset. 
Toward the end-to-end applications in real-world it becomes a higher importance of having also datasets with actions labels and time awareness. 
We serve the early-recognition metric as a first step towards the time awareness. 

\section*{LLM Usage Statement}
We used generative AI tools, ChatGPT and DeepL, for grammar and spelling corrections, as well as for literature search and discovery during the preparation of the related work. All information obtained with AI assistance was independently verified by the authors against the original sources. 
Generative AI tools, i.e.\ ChatGPT and Claude, were also used for code assistance, specifically to improve the LiDAR tracking and adapt the existing image-tracking code to LiDAR data. All other code was written manually or reused from publicly available sources, which are referenced in the respective scripts. Generative AI was not used for the recording setup, data collection, or data annotation, these processes were conducted entirely by the authors. 
The authors reviewed and verified all AI-assisted contributions and take full responsibility for the final content of this work. 

\section*{Acknowledgment}
This work is supported by the German Federal Ministry for Economic Affairs and Energy via ``NXT GEN AI METHODS'', grant no.\ 19A23014Q. This work has been funded by the H2020 project AIFORS under grant agreement no.\ 952275 and supported by the Croatian Science Foundation under contract no.\ DOK-2025-02-5149. We thank Jie Xu and Nam Nguyen for the labeling effort and anonymization of the data, Sofiia Samorodova for the setup of the leaderboard and the whole working group for participation in the recordings.

{
    \small
    \bibliographystyle{ieeenat_fullname}
    \bibliography{main}
}
 
\clearpage
\setcounter{page}{1}
\maketitlesupplementary

\appendix

This appendix provides additional information about dataset acquisition and annotation, split construction and composition, qualitative benchmark results, the evaluation-server protocol, auxiliary sensor streams, and the KnUT dataset card.

\section{Dataset Construction and Reproducibility}

\subsection{Sensor rig}

\begin{figure*}[h]
    \centering
    \begin{subfigure}[b]{0.3\textwidth}
    
    \includegraphics[width=1.25\textwidth, trim = {1cm 6.9cm 3.8cm 0}, clip]{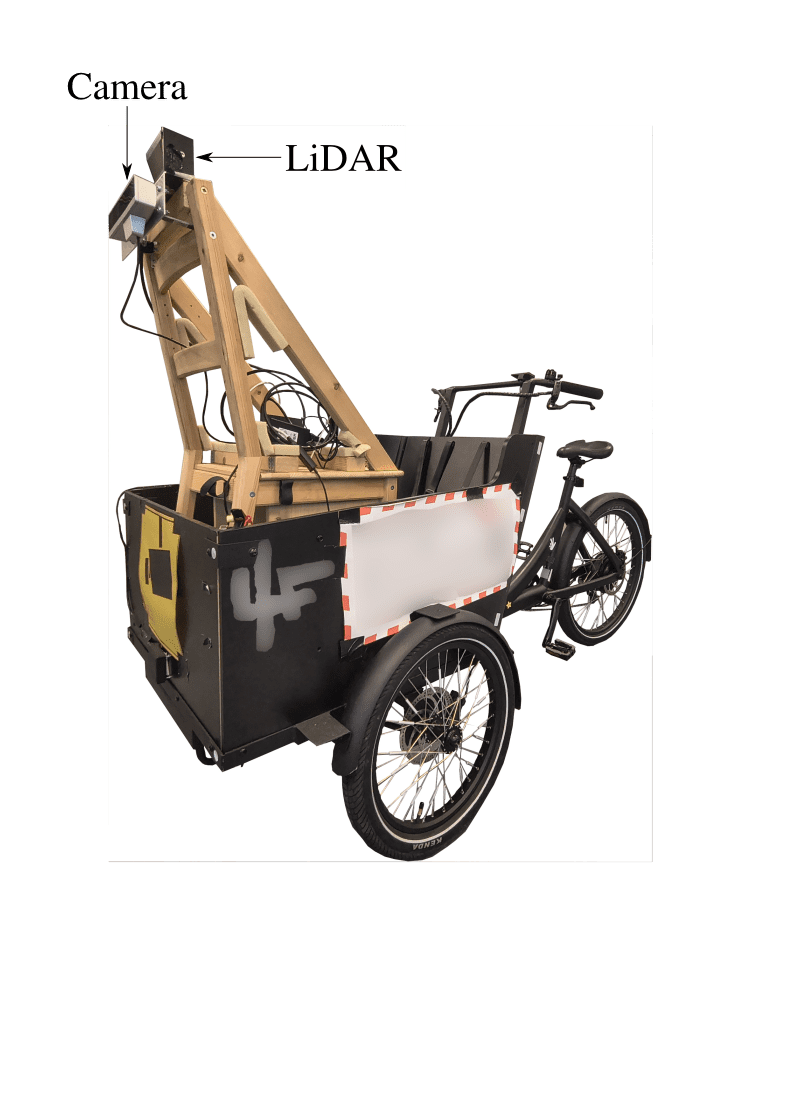}
    \label{fig:recordingsetup}
    \end{subfigure}
    \hfill
    \begin{subfigure}[b]{0.3\textwidth}
        \includegraphics[width=\textwidth]{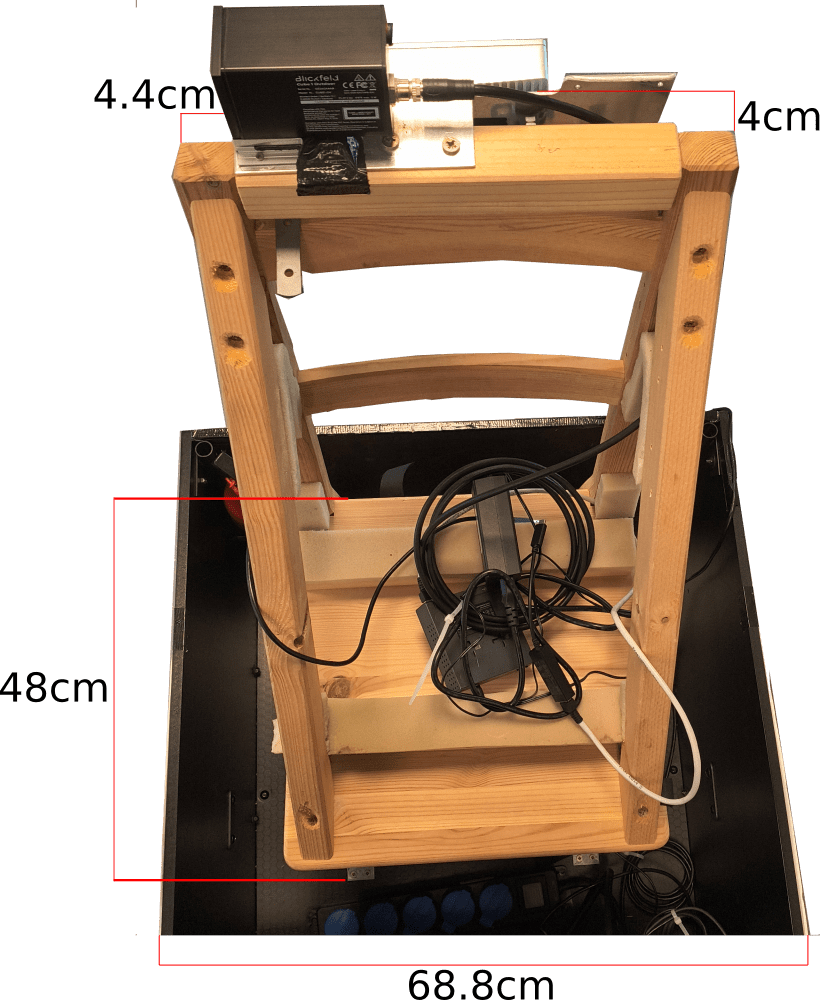}
        \label{fig:topdownview}
    \end{subfigure}
    \hfill
    \begin{subfigure}[b]{0.3\textwidth}
        \includegraphics[width=\textwidth]{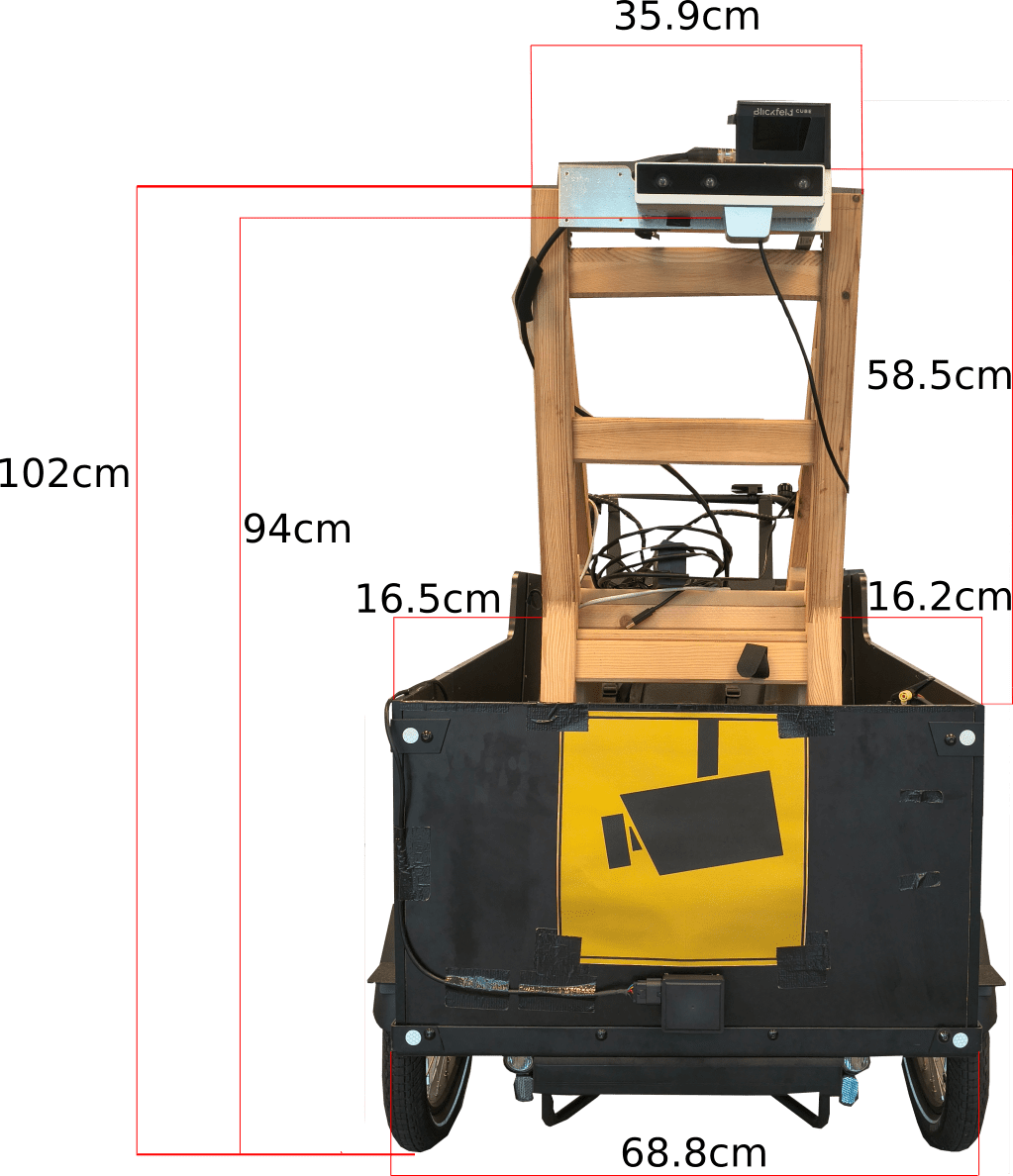}
        \label{fig:frontview}
    \end{subfigure}
    \caption{Acquisition platform and sensor mounting geometry. (a) Cargo bicycle with the removable sensor rig mounted in the cargo box. (b) Top view showing the camera and LiDAR origins and their lateral and longitudinal displacement. (c) Front view showing sensor heights and lateral offsets.}
    \label{fig:technicaldrawing}
\end{figure*}

\Cref{fig:technicaldrawing} illustrates the recording platform and the relative placement of the camera and LiDAR sensors. We use a bicycle instead of a car as the recording vehicle, as it is a cost-effective and environmentally friendly alternative that can achieve comparable speeds to cars in urban environments. Moreover, bicycles can access areas such as bicycle lanes and pedestrian zones that are inaccessible or restricted to cars. This broadens the range of recording environments and makes KnUT relevant to other autonomous systems, such as delivery robots~\cite{Alverhed2024-yy}.

\subsection{Annotation pipeline}
\label{sec:appendixlabeling}
We provide a detailed description of our annotation procedure, as an extension of 
\cref{ch:labeling}. 
\Cref{fig:Labeling pipeline} shows a diagram of our annotation pipeline, described below.

\paragraph{Pre-labeling}
We fine-tune VLTSeg~\citep{huemmer2024accv} on Cityscapes images with reduced sizes of $819\times 409$. 
We use VLTSeg for pre-labeling to the Cityscapes~\citep{Cordts2016Cityscapes} taxonomy since it has shown good generalization under domain shifts. 
However, by manual inspection we observed miss-classification errors in the predictions of VLTSeg.
For reducing the annotation effort and focus on the main points of OoD and autonomous driving we refrain from re-annotating everything. Instead, we focus on six main class groups relevant for the driving domain: road, sidewalk, terrain, vehicles, persons and bicycles. Inside of vehicles, we group car, truck, trailer, caravans and motorcycles and for persons we include pedestrians as well as riders. 
In the following step, we relabel in the area of that six classes and the OoD area.

\paragraph{Labeling} We use SAM3~\citep{carion2025sam3segmentconcepts} as our labeling tool, since it works well for object segmentation and most foreground detection. 
SAM3 does not inherently identify (OoD) objects, instead, we use its interactive clicking mode to prompt the segmentation of manually identified objects. This allows us to refine object masks efficiently.
Additionally, sequences can be used as input and therefore, tracking objects is possible. 
For reproducibility we also add the code for it in the supplementary material. SAM3 replaced misclassified classes, especially in the foreground well. However, for background object or for difficult labeled objects, due to lighting condition as well as for worse distinguishable objects SAM3 fails. Therefore, we used Labelme~\citep{labelme} for manual corrections. 

In cases where an object is re-classified or new annotated via SAM3 or manual corrections, failures on the boundary of those re-labeled object can occur. 
Therefore, we use a manual pipeline, producing a mask of miss-classification and insert the correct mask via nearest-neighbor approach. 

\paragraph{LiDAR annotations}
The instance segmentation for images is used as a pre-labeling for our LiDAR data. We map the LiDAR point clouds into the image space. Therefore, we obtain a point-wise instance mapping for the LiDAR points. However, the synchronization is only up to $20$ ms. It is possible, that due to the moving of the recording vehicle, mapped class points can mapped to wrong instances. Especially on the boundary or on far away objects this happens. 
We use SegmentsAI~\citep{segmentsai} for manual labeling, since there is no similar method like SAM3 for 3D point clouds. After the manual labeling for LiDAR point clouds, the instance annotation is finished. 

As a last step, we remap all instances to the OoD class, obtaining a semantic version for OoD objects.

\section{Dataset Analysis}
\begin{figure}[h]
    \centering
    \includegraphics[width=0.35\textwidth]{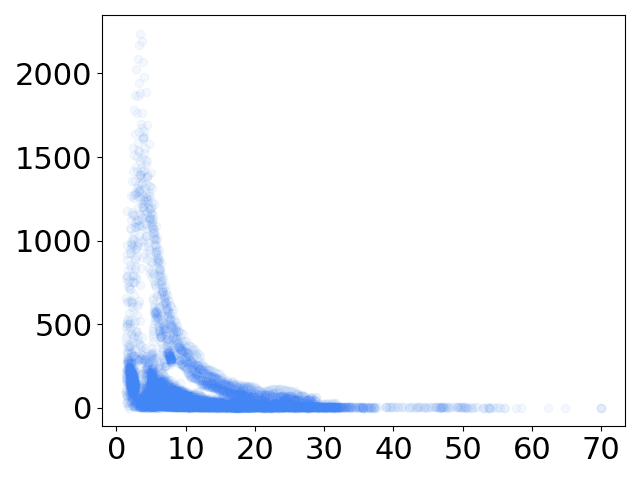}
    \caption{Ratio between OoD object size and distance, showing for LiDAR point clouds. }
    \label{fig:size_dist}
\end{figure}

\Cref{fig:size_dist} shows the ratio between a size of an object, measured in points, and distance to the sensor.  
Most objects are relatively small and located within 30 meters. However, the dataset also includes large objects at close range and small objects at greater distances, covering a broad range of object scales and distances.

\section{Qualitative Examples}

\subsection{OoD Scenarios}
\label{app:vis_val_data}
\begin{figure*}[h]
    \centering
    \begin{subfigure}{.32\textwidth}
        \includegraphics[height=0.8\textwidth, angle=90]{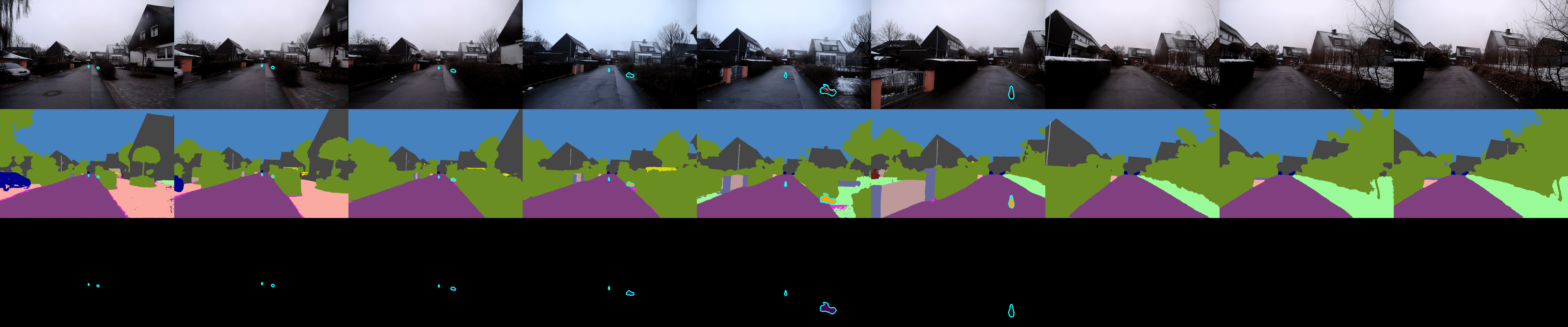}
        \caption{Classical OoD}
        \label{fig:classicaloodlabels}
    \end{subfigure}
    \begin{subfigure}{.32\textwidth}
        \includegraphics[height=0.8\textwidth, angle= 90]{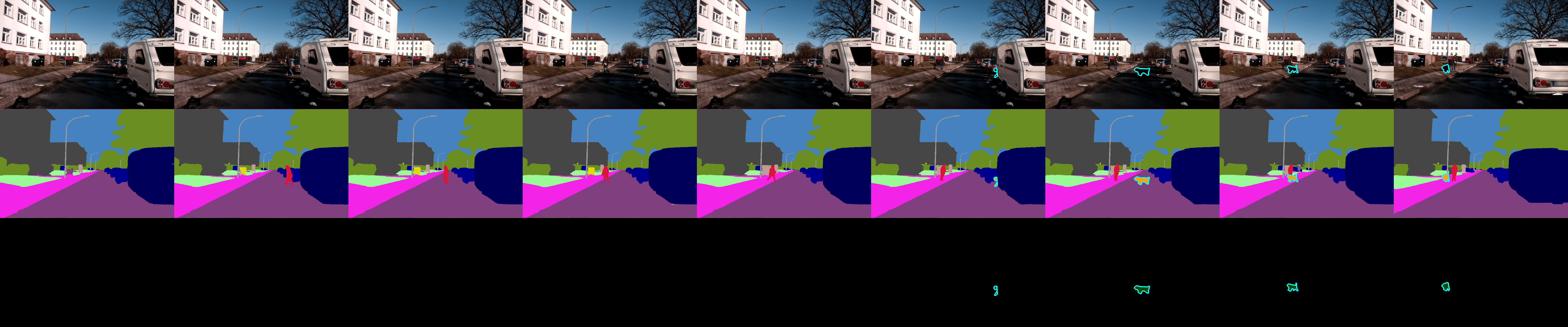}
        \caption{Occlusion}
        \label{fig:occlusionlabels}
    \end{subfigure}
    \begin{subfigure}{0.32\textwidth}
        \includegraphics[height=0.8\textwidth, angle=90]{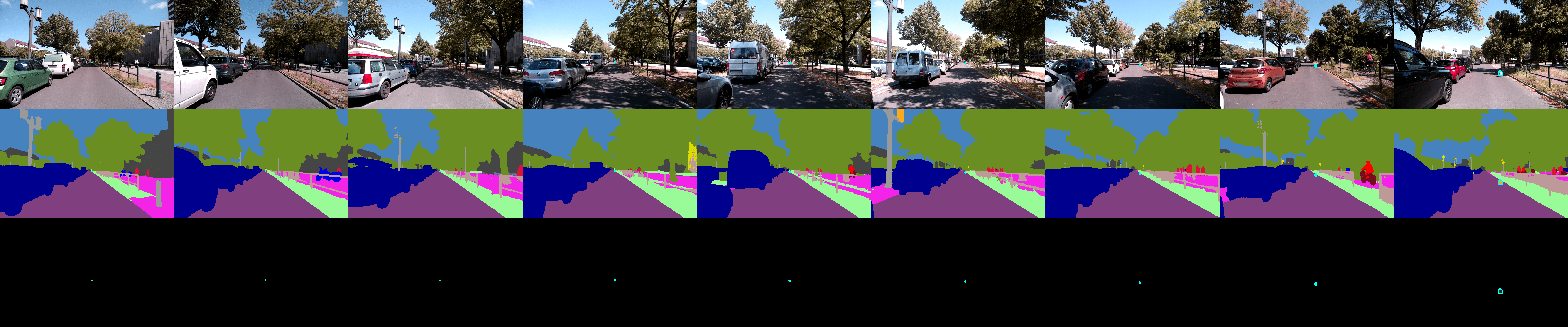}
        \caption{Remote sensing}
        \label{fig:remotesensinglabels}
    \end{subfigure}
    \caption{Three different kinds of OoD scenarios: Classical OoD, where the distance of each object to the recording vehicle is smaller than 20 meters, Occlusion where at least one OoD object is covered by another (not necessarily OoD) object, Remote sensing, where an OoD object is fare away from the recording vehicle and it drives towards the object.}
    \label{fig:validationexamplewithlabeles}
\end{figure*}

We introduce three types of OoD scenarios: Occlusion, remote sensing, and classical OoD scenes, define as, an object is only partially covered from a known class, and the distance of the OoD instances is less than $20$ meters. Examples of those tasks are shown in \cref{fig:validationexamplewithlabeles}. In contrast to \cref{fig:example_oodtasks}, \cref{fig:validationexamplewithlabeles} shows additionally the semantic annotation as well as the instance annotation for the OoD objects.  

\subsection{Diversity of KnUT Data}
\begin{figure*}[h]
    \centering
    \begin{subfigure}[t]{0.32\textwidth}
        \includegraphics[width=\textwidth]{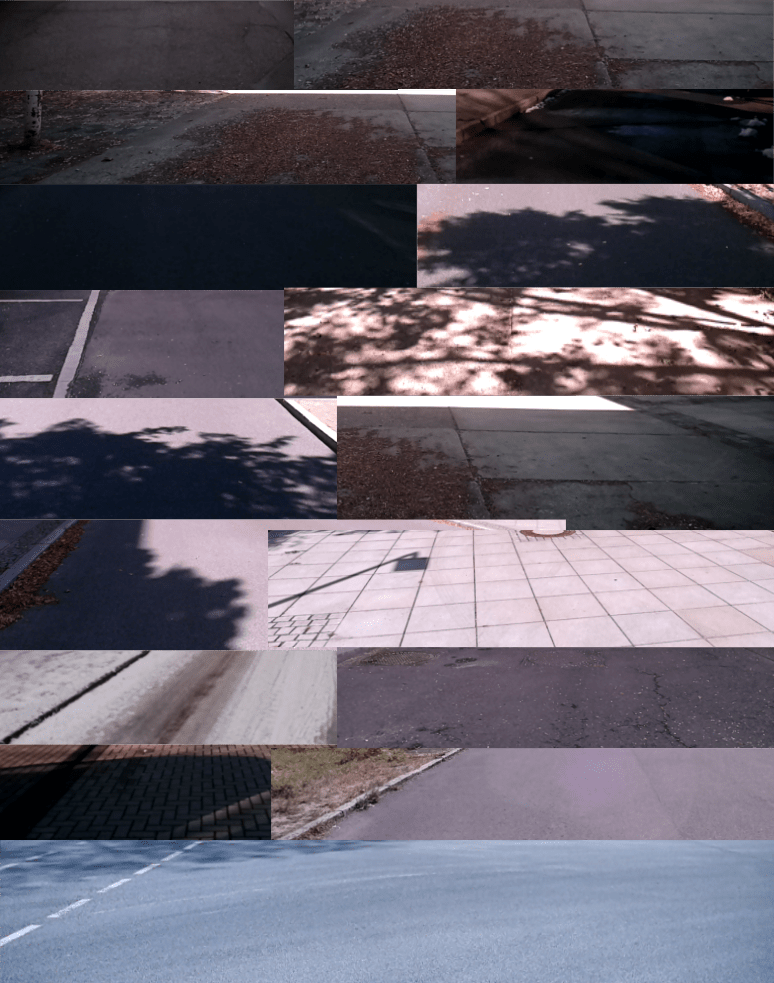}
        \caption{Different texture of road.}
        \label{fig:roadsurroundings}
    \end{subfigure}
    \hfill
    \begin{subfigure}[t]{0.32\textwidth}
        \includegraphics[width=\textwidth]{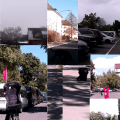}
        \caption{Different lighting condition for OoD data (due to the privacy of test data, only validation data are shown).}
        \label{fig:lightningcondition}
    \end{subfigure}
    \hfill
    \begin{subfigure}[t]{0.32\textwidth}
        \includegraphics[width=\textwidth]{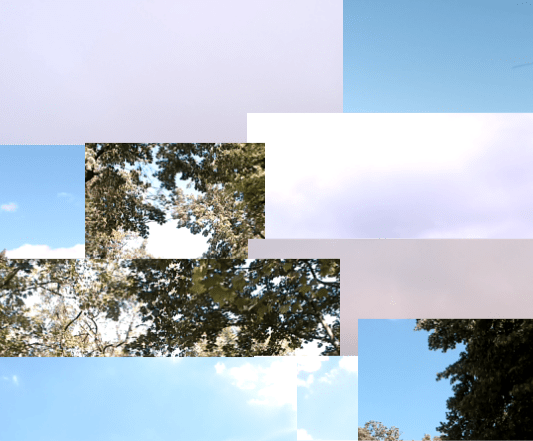}
        \caption{Different weather condition for all data. }
    \end{subfigure}
    \caption{Diversity of KnUT data. Diversity of surrounding and roads are shown in (a). Different lighting condition for OoD data, depending on weather as well as shadows are shown in (b). In (c) different weather condition are shown.}
    \label{fig:diversity}
\end{figure*}

\Cref{fig:diversity} provides an overview of the diversity of our data. We distinguish between the texture of the road, i.e.\ is the asphalt plane, or has it some holes, patches or something else, as well as if there is something covering the street like snow, or are this roads, which are not or only with a slow speed usable for vehicles. Furthermore, lightning condition are shown, i.e.\ is the road bright or gray, or is the whole street mostly in shadow. We argue, that lightning condition always influence the visibility of an objects, in the sense, that in brightening condition, objects would be better visible as for gray or dark conditions. It also make differences, between shadow, which shown different bright and dark areas on the street at the same time, or only gray, which shows the majority of the street is gray, due to clouds or something. We further provide in  ~\cref{fig:diversity} OoD objects and how they look like in different lightning condition. This is shown for validation data only. 

\section{Complexity of KnUT}
\label{sec:complexity_of_knut}
In the main paper we claim that the complexity of KnUT is one of the key points of the new dataset, and go beyond the common benchmarks like SMIYC~\cite{chan2021segmentmeifyoucan}. To give an overview of the complexity, and show that KnUT is complex, we analyzed the detection task for different categories: 
\begin{enumerate}
    \item Weather condition: Sunny, Cloudy, Snowy
    \item Lightning condition: Bright, Shadow, Gray
    \item Road condition: Smooth asphalt, Patched asphalt, Rest
    \item Moving objects
    \item Sizes: All, Large, Medium, Small
    \item Cases: Classic, Occlusion, Remote Sensing
\end{enumerate}
For weather conditions, we distinguish between sunny, cloudy and snowy, whereby the latter is defined as misty weather. Cloudy includes sequences, where the sky is cloudy, but also some parts of classical blue sky. Sunny is defined as a complete sunny sky, without any clouds. Lightning condition include bright, shadow and gray. The point to define is the light on the OoD-object. Shadow and gray are distinguish regarding the lightning, such that shadow comes from vegetation and gray from the sky. For road condition we also distinguish between three parts: smooth asphalt, patched asphalt and rest. Smooth asphalt is defined as plain road, without any wholes or patches. For patched asphalt, it is still a road, but includes wholes and patches. The rest includes everything, like parking slots, sidewalks and unpaved roads. For the sizes, we distinguish between three sizes, and include as a fourth one all sequences, which serve as the comparison metric for the sizes. The cases are already discussed in \cref{fig:example_oodtasks}.

\subsection{Complexity of OoD Detection}
\begin{table*}[ht]
\centering
\caption{Detection results (AP~$\uparrow$ and FPR95~$\downarrow$) in \% for all scenarios and object sizes across all four models and different conditions.}
\label{tab:detection}
\resizebox{0.8\textwidth}{!}{%
\begin{tabular}{l|l|cc|cc|cc|cc}
\toprule
\textbf{Scenario} & \textbf{Size} & \multicolumn{2}{c}{\textbf{UNO}} & \multicolumn{2}{c}{\textbf{SynBoost}} & \multicolumn{2}{c}{\textbf{Entr. Max}} & \multicolumn{2}{c}{\textbf{Max Soft.}} \\
\cmidrule(lr){3-4} \cmidrule(lr){5-6} \cmidrule(lr){7-8} \cmidrule(lr){9-10} 
 &  & AP (\%) & FPR95 (\%) & AP (\%) & FPR95 (\%) & AP (\%) & FPR95 (\%) & AP (\%) & FPR95 (\%) \\
\midrule
\multicolumn{10}{l}{\textit{Aggregate}} \\
\quad Aggregate & All & 80.61 & 8.02 & 19.95 & 39.54 & 19.15 & 52.06 & 7.77 & 44.64 \\
\quad  & Large & 84.30 & 2.92 & 19.42 & 39.88 & 18.82 & 56.84 & 7.49 & 45.06 \\
\quad  & Medium & 44.97 & 91.01 & 4.97 & 38.76 & 2.03 & 29.45 & 1.85 & 42.91 \\
\quad  & Small & 18.54 & 94.60 & 0.70 & 30.66 & 0.09 & 26.18 & 0.20 & 38.72 \\
\midrule
\multicolumn{10}{l}{\textit{Moving Objects}} \\
\quad Moving Objects & All & 61.96 & 90.04 & 14.07 & 36.56 & 18.41 & 25.07 & 7.12 & 39.13 \\
\quad  & Large & 67.44 & 86.91 & 13.14 & 23.65 & 19.43 & 17.80 & 5.71 & 38.12 \\
\quad  & Medium & 33.10 & 91.19 & 4.36 & 47.26 & 4.26 & 33.92 & 3.59 & 41.35 \\
\quad  & Small & 6.14 & 93.59 & 0.34 & 38.18 & 0.07 & 34.69 & 0.19 & 33.85 \\
\midrule
\multicolumn{10}{l}{\textit{Weather}} \\
\quad Sunny & All & 76.15 & 21.60 & 18.96 & 28.96 & 28.96 & 16.99 & 7.48 & 31.77 \\
\quad  & Large & 78.54 & 15.23 & 18.74 & 28.12 & 30.59 & 15.19 & 7.67 & 30.34 \\
\quad  & Medium & 46.91 & 88.12 & 3.58 & 36.25 & 0.87 & 29.21 & 0.59 & 43.54 \\
\quad  & Small & 13.72 & 93.54 & 0.50 & 28.95 & 0.05 & 25.39 & 0.17 & 37.72 \\
\quad Cloudy & All & 92.03 & 0.88 & 21.68 & 69.78 & 6.53 & 83.32 & 8.86 & 77.34 \\
\quad  & Large & 93.53 & 0.58 & 21.03 & 70.20 & 6.02 & 83.85 & 8.72 & 77.98 \\
\quad  & Medium & 21.94 & 84.52 & 5.98 & 38.04 & 0.58 & 48.22 & 0.61 & 53.32 \\
\quad  & Small & 1.93 & 98.18 & 0.09 & 56.89 & 0.16 & 24.08 & 0.03 & 31.89 \\
\quad Snowy & All & 82.06 & 77.19 & 37.71 & 27.69 & 40.34 & 25.52 & 14.07 & 55.61 \\
\quad  & Large & 84.49 & 4.81 & 39.10 & 26.42 & 41.54 & 23.81 & 14.73 & 56.17 \\
\quad  & Medium & 26.55 & 99.87 & 3.99 & 48.03 & 0.51 & 32.34 & 0.39 & 44.35 \\
\quad  & Small & 0.54 & 99.19 & 0.14 & 6.14 & 0.04 & 10.65 & 0.26 & 12.38 \\
\midrule
\multicolumn{10}{l}{\textit{Lightning}} \\
\quad Bright & All & 74.72 & 33.55 & 21.10 & 31.81 & 31.77 & 17.30 & 9.57 & 30.52 \\
\quad  & Large & 77.29 & 18.42 & 20.83 & 31.10 & 33.79 & 14.78 & 10.02 & 28.72 \\
\quad  & Medium & 48.54 & 90.14 & 4.07 & 37.37 & 0.84 & 31.45 & 0.70 & 42.78 \\
\quad  & Small & 15.87 & 95.19 & 0.75 & 29.98 & 0.06 & 26.43 & 0.24 & 42.08 \\
\quad Gray & All & 92.03 & 0.88 & 21.68 & 69.78 & 6.53 & 83.32 & 8.86 & 77.34 \\
\quad  & Large & 93.53 & 0.58 & 21.03 & 70.20 & 6.02 & 83.85 & 8.72 & 77.98 \\
\quad  & Medium & 21.94 & 84.52 & 5.98 & 38.04 & 0.58 & 48.22 & 0.61 & 53.32 \\
\quad  & Small & 1.93 & 98.18 & 0.09 & 56.89 & 0.16 & 24.08 & 0.03 & 31.89 \\
\quad Shadow & All & 79.43 & 12.15 & 19.81 & 25.49 & 27.93 & 18.22 & 6.19 & 36.29 \\
\quad  & Large & 81.63 & 3.58 & 20.17 & 24.60 & 29.13 & 16.86 & 6.21 & 35.50 \\
\quad  & Medium & 41.98 & 95.44 & 3.07 & 37.42 & 0.87 & 27.56 & 0.45 & 45.20 \\
\quad  & Small & 8.23 & 93.83 & 0.16 & 24.81 & 0.04 & 23.19 & 0.09 & 29.80 \\
\midrule
\multicolumn{10}{l}{\textit{Road}} \\
\quad Patched Asphalt & All & 90.88 & 1.59 & 12.75 & 52.26 & 8.31 & 77.30 & 6.20 & 66.72 \\
\quad  & Large & 93.07 & 0.64 & 11.49 & 55.39 & 7.94 & 78.00 & 5.32 & 68.42 \\
\quad  & Medium & 32.30 & 97.37 & 4.19 & 17.29 & 0.73 & 22.11 & 2.05 & 17.85 \\
\quad  & Small & 5.66 & 97.85 & 0.23 & 7.91 & 0.04 & 18.06 & 0.22 & 14.53 \\
\quad Smooth Asphalt & All & 79.99 & 3.63 & 20.11 & 27.18 & 33.74 & 18.44 & 7.15 & 31.38 \\
\quad  & Large & 82.36 & 2.35 & 19.99 & 26.72 & 35.42 & 16.67 & 7.39 & 30.20 \\
\quad  & Medium & 50.54 & 19.53 & 3.43 & 32.90 & 1.05 & 33.21 & 0.45 & 44.83 \\
\quad  & Small & 14.85 & 93.74 & 0.55 & 28.88 & 0.06 & 25.16 & 0.16 & 36.34 \\
\quad Rest & All & 74.80 & 82.21 & 28.04 & 45.44 & 12.08 & 34.94 & 12.20 & 55.16 \\
\quad  & Large & 77.32 & 79.52 & 28.36 & 42.82 & 11.89 & 34.30 & 12.60 & 54.26 \\
\quad  & Medium & 27.25 & 95.80 & 6.92 & 60.73 & 0.54 & 39.71 & 0.46 & 65.26 \\
\quad  & Small & 1.47 & 98.08 & 0.12 & 60.46 & 0.11 & 30.73 & 0.09 & 47.54 \\
\midrule
\multicolumn{10}{l}{\textit{Cases}} \\
\quad Classic & All & 67.81 & 87.74 & 19.63 & 32.83 & 13.85 & 27.25 & 6.76 & 45.23 \\
\quad  & Large & 70.30 & 86.69 & 19.43 & 31.08 & 13.73 & 24.41 & 6.72 & 43.56 \\
\quad  & Medium & 35.66 & 91.60 & 4.25 & 46.09 & 0.82 & 44.50 & 0.64 & 55.12 \\
\quad  & Small & 7.35 & 98.12 & 0.65 & 39.77 & 0.09 & 30.60 & 0.15 & 69.14 \\
\quad Occlusion & All & 81.61 & 11.19 & 24.94 & 29.01 & 23.08 & 19.17 & 9.08 & 33.05 \\
\quad  & Large & 83.43 & 3.15 & 25.13 & 27.16 & 24.12 & 17.96 & 9.10 & 33.15 \\
\quad  & Medium & 45.41 & 91.09 & 3.05 & 39.50 & 0.40 & 24.15 & 0.63 & 31.44 \\
\quad  & Small & 8.91 & 94.86 & 0.20 & 25.71 & 0.04 & 27.06 & 0.06 & 32.01 \\
\quad Remote Sensing & All & 86.53 & 1.17 & 17.14 & 41.75 & 28.34 & 67.18 & 7.36 & 48.31 \\
\quad  & Large & 88.94 & 0.66 & 16.60 & 42.40 & 29.12 & 69.24 & 7.53 & 49.40 \\
\quad  & Medium & 47.42 & 10.50 & 4.07 & 23.38 & 0.99 & 25.66 & 0.65 & 41.29 \\
\quad  & Small & 15.18 & 91.72 & 0.41 & 26.37 & 0.07 & 23.46 & 0.20 & 30.45 \\
\bottomrule
\end{tabular}
}
\end{table*}
KnUT exhibits a high degree of complexity with regard to OoD cases - classic, remote sensing and occlusion - as well as the road, weather and lightning conditions. Furthermore, an important factor is the variation in object sizes. In general, as shown in \cref{tab:detection}, the smaller the object the lower the AP value. Therefore, we can claim that small OoD objects can be detected, but their localization is not precise. For moving objects, no significant impact on the detection task is measurable. This is the result of the frame-wise analysis for detection, such that its detection is more influenced by other categories, such as lightning or road condition. 
Furthermore, lightning and weather conditions have a highly impact on the detection metrics. The results in \cref{tab:detection} show that different conditions complicate the detection which underlines the complexity of reality for KnUT.
Comparing the results of the given models to SMIYC~\cite{chan2021segmentmeifyoucan}, all four models have a significant drop in performance of AP. It supports the claim, that KnUT is much more complex then previous benchmarks.

\subsection{OoD Tracking}
\begin{table*}[ht]
\centering
\caption{Tracking results (MOTP~$\downarrow$ and MOTA~$\uparrow$) for all scenarios (size: all) across all four models and different conditions.}
\label{tab:tracking}
\resizebox{\textwidth}{!}{%
\begin{tabular}{l|cc|cc|cc|cc}
\toprule
\textbf{Scenario} & \multicolumn{2}{c}{\textbf{UNO}} & \multicolumn{2}{c}{\textbf{SynBoost}} & \multicolumn{2}{c}{\textbf{Entr. Max}} & \multicolumn{2}{c}{\textbf{Max Soft.}} \\
\cmidrule(lr){2-3} \cmidrule(lr){4-5} \cmidrule(lr){6-7} \cmidrule(lr){8-9} 
  & MOTP & MOTA & MOTP & MOTA & MOTP & MOTA & MOTP & MOTA \\
\midrule
\multicolumn{9}{l}{\textit{Aggregate}} \\
\quad Aggregate & 7.11 & 0.348 & 22.46 & -8.309 & 29.14 & -3.342 & 41.67 & -23.230 \\
\midrule
\multicolumn{9}{l}{\textit{Moving Objects}} \\
\quad Moving Objects & 18.20 & 0.246 & 30.34 & -7.773 & 31.91 & -4.145 & 50.73 & -22.476 \\
\midrule
\multicolumn{9}{l}{\textit{Weather}} \\
\quad Sunny & 7.42 & 0.369 & 19.56 & -8.503 & 20.51 & -3.150 & 40.23 & -22.637 \\
\quad Cloudy & 5.10 & 0.236 & 34.85 & -6.971 & 62.34 & -4.801 & 44.18 & -26.407 \\
\quad Snowy & 2.11 & 0.244 & 39.18 & -8.159 & 27.06 & -3.149 & 57.10 & -26.041 \\
\midrule
\multicolumn{9}{l}{\textit{Lightning}} \\
\quad Bright & 8.92 & 0.420 & 20.03 & -6.481 & 20.59 & -2.878 & 43.62 & -17.602 \\
\quad Gray & 5.10 & 0.236 & 34.85 & -6.971 & 62.34 & -4.801 & 44.18 & -26.407 \\
\quad Shadow & 3.86 & 0.274 & 21.70 & -11.545 & 21.37 & -3.564 & 37.14 & -30.758 \\
\midrule
\multicolumn{9}{l}{\textit{Road}} \\
\quad Patched Asphalt & 11.72 & 0.348 & 27.60 & -6.110 & 36.50 & -3.906 & 37.28 & -21.793 \\
\quad Smooth Asphalt & 3.93 & 0.393 & 18.28 & -9.725 & 19.93 & -3.209 & 35.80 & -24.536 \\
\quad Rest & 18.98 & 0.210 & 32.61 & -5.232 & 40.83 & -3.427 & 59.11 & -20.049 \\
\midrule
\multicolumn{9}{l}{\textit{Cases}} \\
\quad Classic & 4.57 & 0.253 & 25.72 & -8.207 & 35.70 & -4.067 & 44.01 & -25.774 \\
\quad Occlusion & 13.44 & 0.468 & 25.63 & -7.800 & 27.12 & -3.438 & 49.47 & -20.889 \\
\quad Remote Sensing & 3.78 & 0.324 & 19.95 & -8.554 & 23.66 & -2.834 & 35.49 & -22.436 \\
\bottomrule
\end{tabular}
}
\end{table*}

The tracking task is not common in OoD benchmarks, but there are still a few benchmarks with focus on it, e.g. \cite{SOSCWL}. \Cref{tab:tracking} show the tracking results of the four models for the different conditions. Firstly, moving objects are more complex to detect, comparing to all objects. In particular, the MOTA value drops sharply, which can be interpret as a frequent identity swapping during the tracking. Also, the different road conditions have a significant impact on the tracking: If the road is defined under the category "rest", the MOTP values rise significantly. For the cases, it seems that the complexity or difficulty is model dependent. However, remote sensing shows a higher MOTP error in general. 

\subsection{Early-Recognition}
\begin{table*}[ht]
\centering
\caption{Early recognition results (mFV, hFV, miFV, sFV) for all scenarios across all four models and different conditions.}
\label{tab:early_recognition}
\resizebox{\textwidth}{!}{%
\begin{tabular}{l|cccc|cccc|cccc|cccc}
\toprule
\textbf{Scenario} & \multicolumn{4}{c}{\textbf{UNO}} & \multicolumn{4}{c}{\textbf{SynBoost}} & \multicolumn{4}{c}{\textbf{Entr. Max}} & \multicolumn{4}{c}{\textbf{Max Soft.}} \\
\cmidrule(lr){2-5} \cmidrule(lr){6-9} \cmidrule(lr){10-13} \cmidrule(lr){14-17} 
  & mFV & hFV & miFV & sFV & mFV & hFV & miFV & sFV & mFV & hFV & miFV & sFV & mFV & hFV & miFV & sFV \\
\midrule
\multicolumn{17}{l}{\textit{Aggregate}} \\
\quad Aggregate & 0.027 & 0.055 & 0.091 & -0.055 & 0.100 & 0.382 & 0.098 & -0.050 & -0.201 & 0.376 & -0.297 & -0.415 & -0.664 & -0.387 & -0.728 & -0.750 \\
\midrule
\multicolumn{17}{l}{\textit{Moving Objects}} \\
\quad Moving Objects & -0.438 & -0.052 & -0.363 & -0.805 & -0.170 & 0.139 & -0.196 & -0.346 & -0.383 & 0.350 & -0.485 & -0.747 & -0.742 & -0.235 & -0.857 & -0.933 \\
\midrule
\multicolumn{17}{l}{\textit{Weather}} \\
\quad Sunny & 0.030 & 0.059 & 0.096 & -0.053 & 0.107 & 0.377 & 0.152 & -0.061 & -0.220 & 0.358 & -0.279 & -0.411 & -0.700 & -0.478 & -0.739 & -0.757 \\
\quad Cloudy & 0.155 & 0.274 & 0.744 & -0.083 & 0.151 & 0.435 & -1.000 & 0.097 & -0.123 & 0.468 & -1.000 & -0.538 & -0.550 & -0.212 & -1.000 & -0.798 \\
\quad Snowy & -0.170 & -0.333 & -0.125 & -0.014 & -0.035 & 0.317 & -0.223 & -0.188 & -0.071 & 0.333 & -0.317 & -0.188 & -0.394 & -0.127 & -0.542 & -0.500 \\
\midrule
\multicolumn{17}{l}{\textit{Lightning}} \\
\quad Bright & -0.037 & 0.004 & 0.054 & -0.153 & 0.036 & 0.234 & 0.003 & -0.025 & -0.150 & 0.439 & -0.230 & -0.351 & -0.663 & -0.380 & -0.754 & -0.706 \\
\quad Gray & 0.155 & 0.274 & 0.744 & -0.083 & 0.151 & 0.435 & -1.000 & 0.097 & -0.123 & 0.468 & -1.000 & -0.538 & -0.550 & -0.212 & -1.000 & -0.798 \\
\quad Shadow & 0.094 & 0.000 & 0.111 & 0.119 & 0.186 & 0.587 & 0.286 & -0.138 & -0.298 & 0.218 & -0.355 & -0.485 & -0.695 & -0.507 & -0.678 & -0.811 \\
\midrule
\multicolumn{17}{l}{\textit{Road}} \\
\quad Patched Asphalt & -0.311 & 0.089 & -0.410 & -0.385 & -0.330 & -0.342 & -0.495 & -0.062 & -0.332 & -0.021 & -0.497 & -0.250 & -0.907 & -0.741 & -1.000 & -0.857 \\
\quad Smooth Asphalt & 0.153 & 0.109 & 0.275 & 0.050 & 0.228 & 0.532 & 0.310 & 0.017 & -0.166 & 0.574 & -0.248 & -0.398 & -0.680 & -0.543 & -0.692 & -0.726 \\
\quad Rest & -0.101 & -0.057 & -0.017 & -0.197 & 0.065 & 0.480 & 0.006 & -0.315 & -0.194 & 0.229 & -0.177 & -0.629 & -0.351 & 0.064 & -0.366 & -0.757 \\
\midrule
\multicolumn{17}{l}{\textit{Cases}} \\
\quad Classic & 0.048 & -0.085 & 0.124 & 0.039 & 0.218 & 0.366 & 0.324 & -0.294 & -0.089 & 0.316 & -0.240 & -0.279 & -0.542 & -0.330 & -0.664 & -0.525 \\
\quad Occlusion & -0.149 & 0.224 & 0.027 & -0.442 & -0.140 & 0.251 & -0.236 & -0.206 & -0.465 & 0.356 & -0.491 & -0.754 & -0.817 & -0.215 & -0.925 & -0.952 \\
\quad Remote Sensing & -0.020 & 0.031 & -0.166 & 0.044 & 0.033 & 0.578 & -0.096 & -0.044 & -0.205 & 0.533 & -0.309 & -0.347 & -0.752 & -0.797 & -0.712 & -0.761 \\
\bottomrule
\end{tabular}
}
\end{table*}

With regard to the new task of Early-recognition, the results of the four models indicate, visible in \cref{tab:early_recognition}, that none of them can actually solve the task. Although the task is of great importance for AD, no state-of-the-art model of other benchmarks can solve this task. For a solved task, FV must be close to one. Except for UNO, which does not show a size dependency, all other models demonstrate that the larger an object is, the earlier it is recognized. This underlines the importance of a new OoD dataset. Moving objects are recognized later, regardless of their size. This highlights the importance of OoD data under real-world conditions. Of the three cases - classic, occlusion and remote sensing - remote sensing exhibits the lowest values for early recognition, which can be interpreted as a challenge in detecting such distant objects as early as possible. 

With this analysis, we can show that for all three tasks, KnUT has a high complexity and the especially for detecting, where some comparison is possible, we can show that the models drop in performance. 
\section{Visualization of Baseline Results}
\label{app:vis_baselines}
\begin{figure*}[h]
    \begin{minipage}[c]{0.8\textwidth}
    \begin{subfigure}{0.32\textwidth}
        \includegraphics[width=\textwidth]{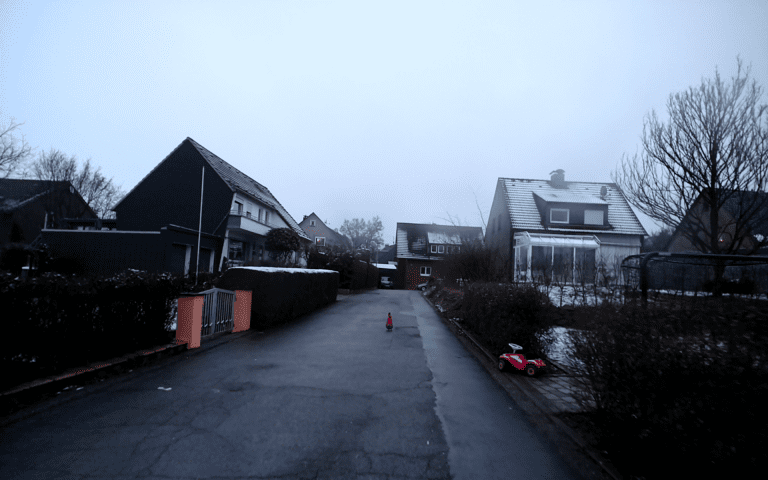}
    \end{subfigure}
    \begin{subfigure}{0.32\textwidth}
        \includegraphics[width=\textwidth]{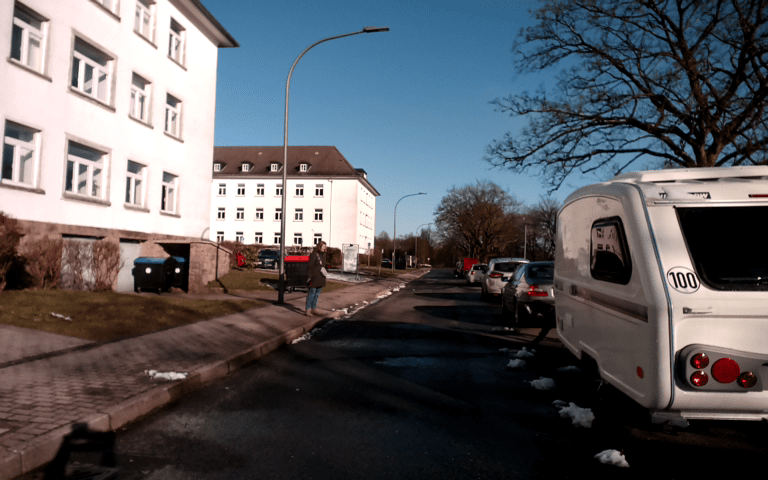}
    \end{subfigure}
    \begin{subfigure}{0.32\textwidth}
        \includegraphics[width=\textwidth]{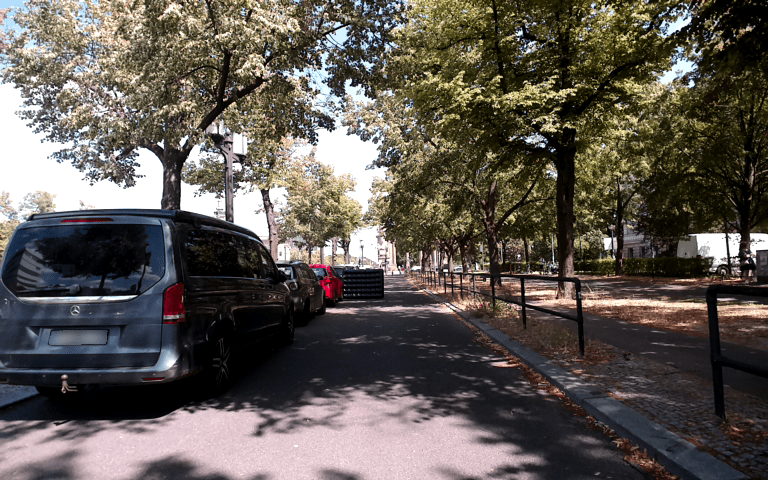}
    \end{subfigure}
    \end{minipage}
    \begin{minipage}[c]{0.19\textwidth}
 \captionsetup{justification=raggedright, singlelinecheck=false}
        \subcaption{RGB images}
        \end{minipage}

    \begin{minipage}[c]{0.8\textwidth}
        \begin{subfigure}{0.32\textwidth}
            \includegraphics[width=\textwidth]{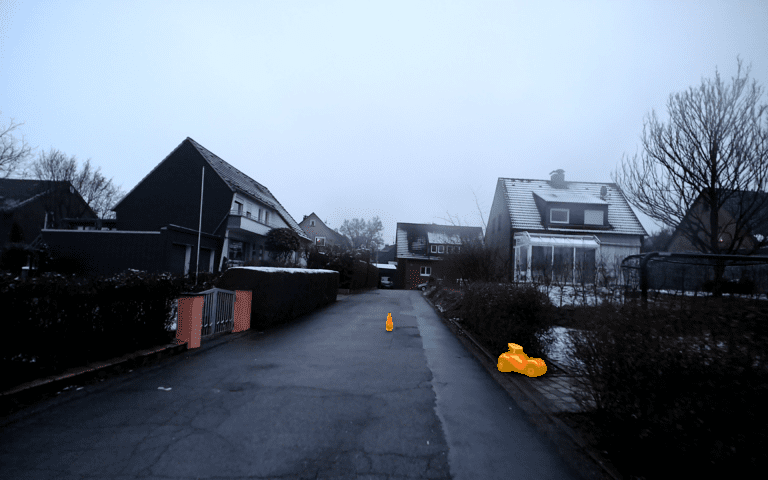}
        \end{subfigure}
        \begin{subfigure}{0.32\textwidth}
            \includegraphics[width=\textwidth]{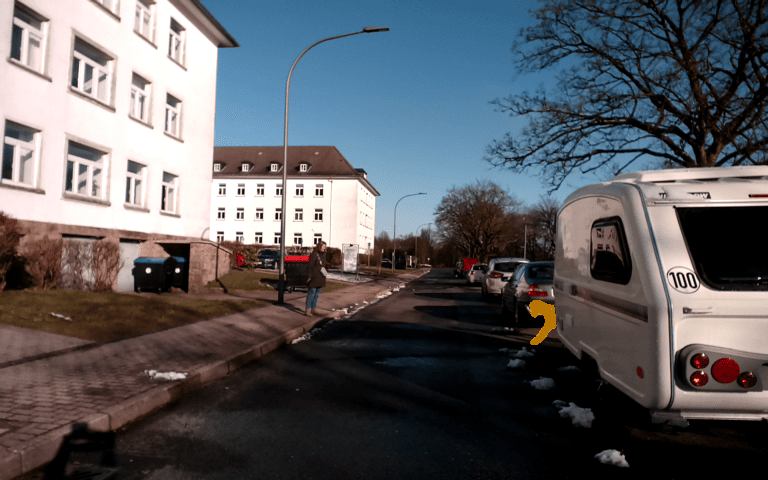}
        \end{subfigure}
        \begin{subfigure}{0.32\textwidth}
            \includegraphics[width=\textwidth]{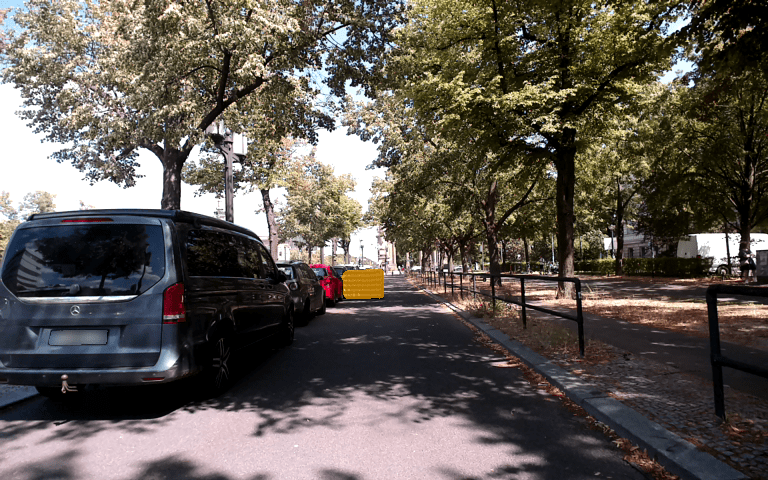}
        \end{subfigure}
    \end{minipage}
    \begin{minipage}[c]{0.19\textwidth}
 \captionsetup{justification=raggedright, singlelinecheck=false}
        \subcaption{Annotated OoD object for image data}
    \end{minipage}

    \begin{minipage}[c]{0.8\textwidth}
        \begin{subfigure}{0.32\textwidth}
            \includegraphics[width=\textwidth]{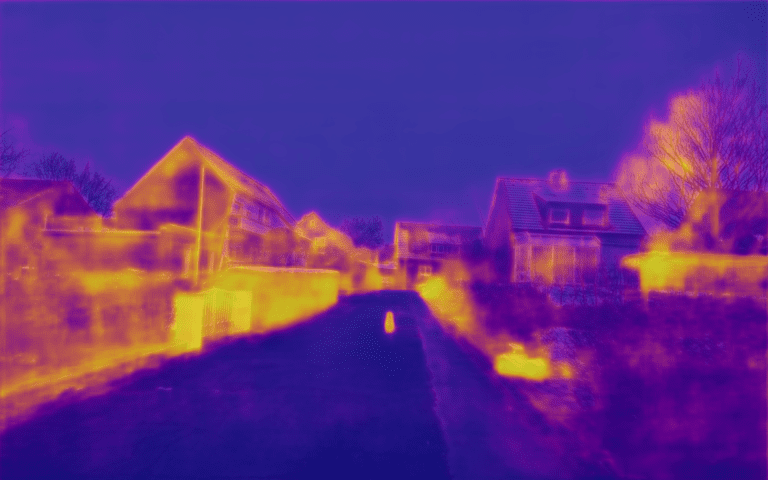}
        \end{subfigure}
        \begin{subfigure}{0.32\textwidth}
            \includegraphics[width=\textwidth]{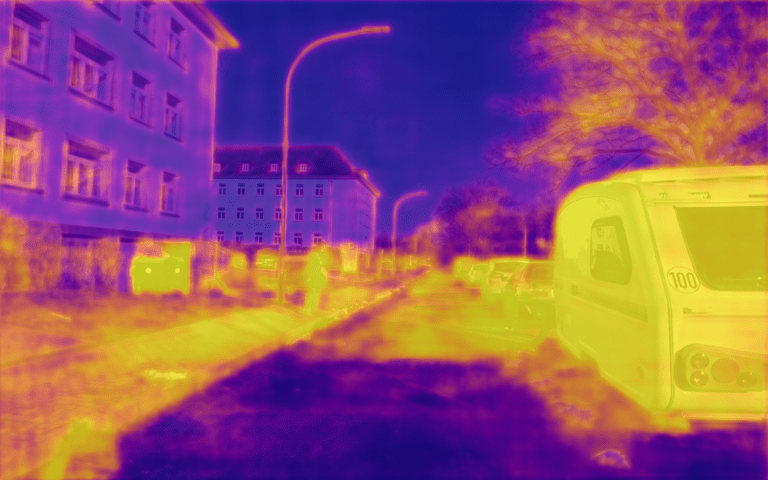}
        \end{subfigure}
        \begin{subfigure}{0.32\textwidth}
            \includegraphics[width=\textwidth]{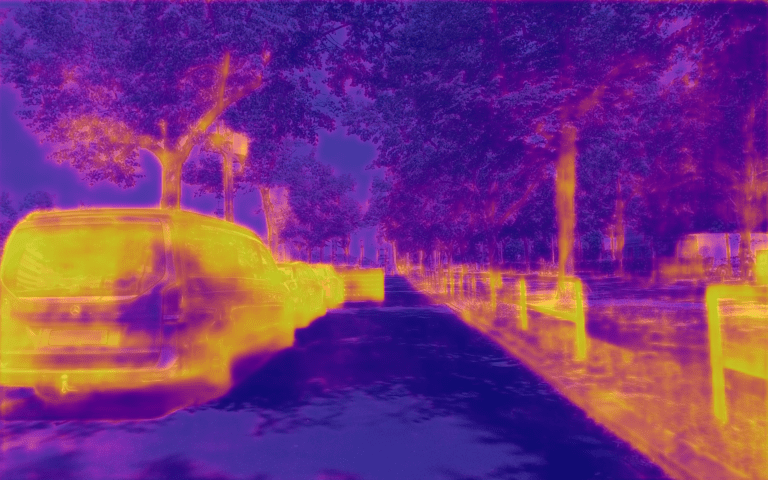}
        \end{subfigure}
    \end{minipage}
    \begin{minipage}[c]{0.19\textwidth}
 \captionsetup{justification=raggedright, singlelinecheck=false}
        \subcaption{Maximized Entropy}
    \end{minipage}

    \begin{minipage}[c]{0.8\textwidth}
        \begin{subfigure}{0.32\textwidth}
            \includegraphics[width=\textwidth]{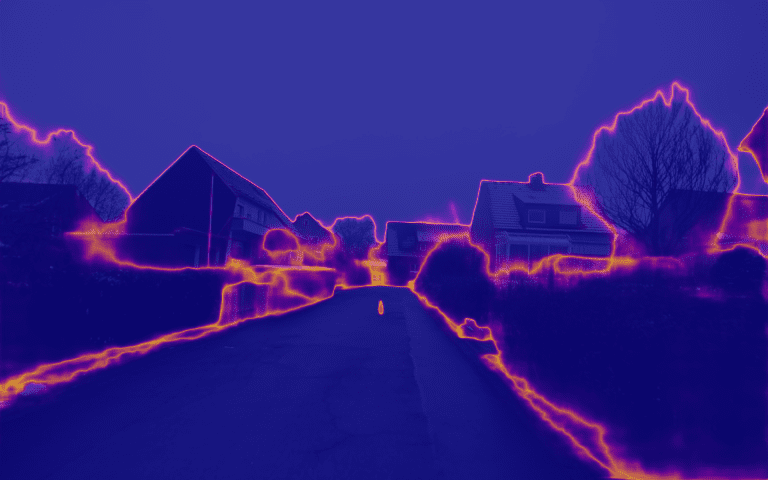}
        \end{subfigure}
        \begin{subfigure}{0.32\textwidth}
            \includegraphics[width=\textwidth]{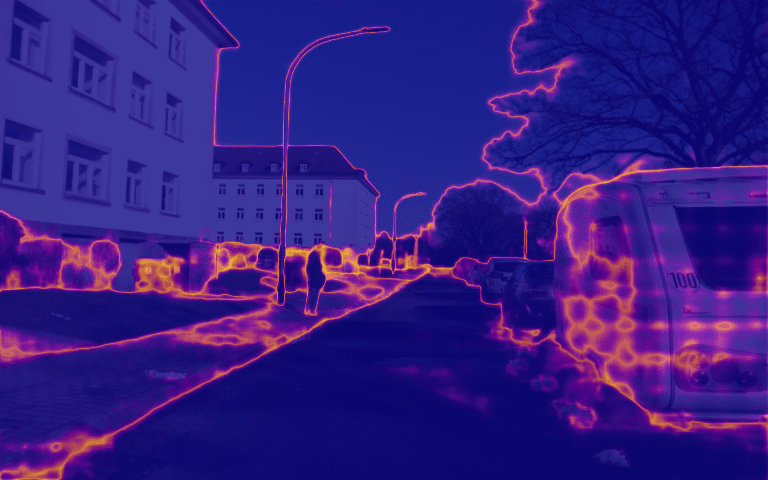}
        \end{subfigure}
        \begin{subfigure}{0.32\textwidth}
            \includegraphics[width=\textwidth]{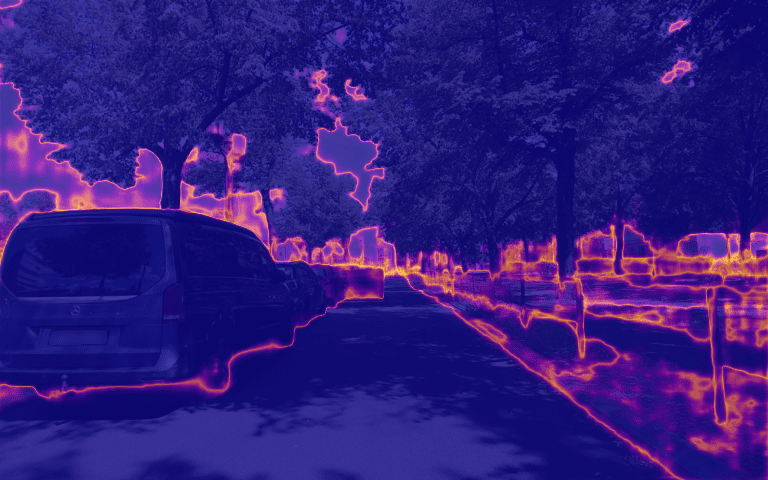}
        \end{subfigure}
    \end{minipage}
    \begin{minipage}[c]{0.19\textwidth}
 \captionsetup{justification=raggedright, singlelinecheck=false}
        \subcaption{Maximized Softmax}
    \end{minipage}

    \begin{minipage}[c]{0.8\textwidth}
        \begin{subfigure}{0.32\textwidth}
            \includegraphics[width=\textwidth]{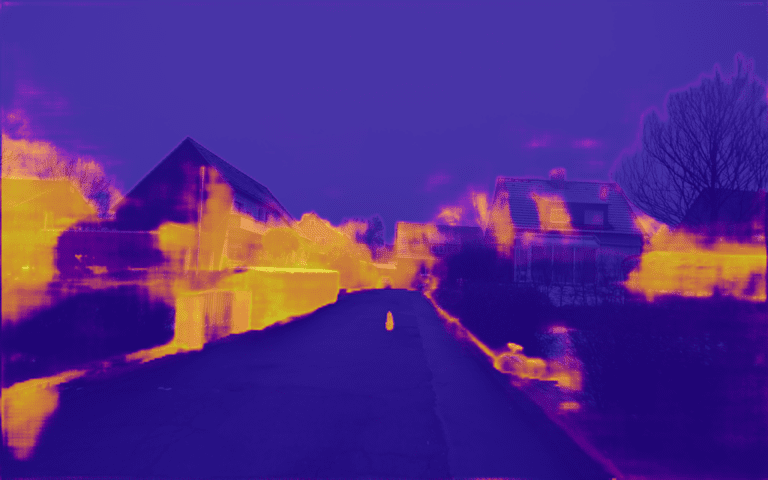}
        \end{subfigure}
        \begin{subfigure}{0.32\textwidth}
            \includegraphics[width=\textwidth]{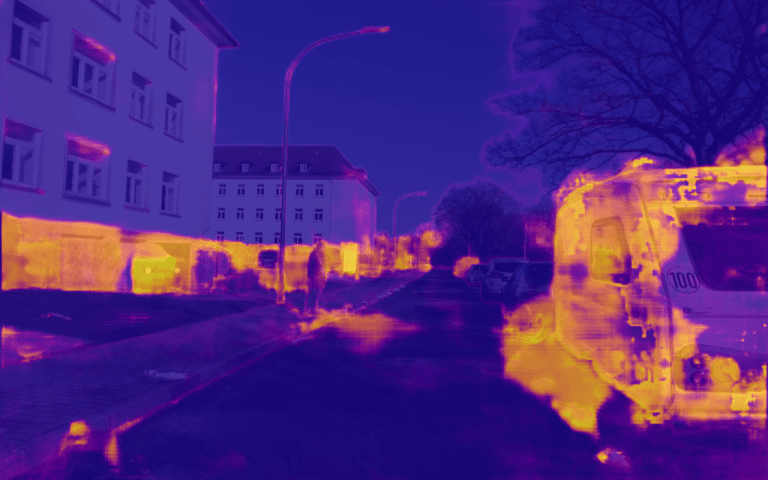}
        \end{subfigure}
        \begin{subfigure}{0.32\textwidth}
            \includegraphics[width=\textwidth]{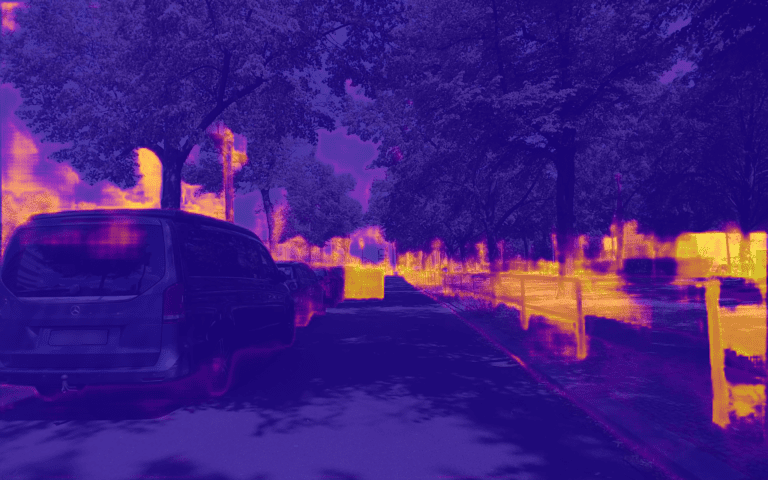}
        \end{subfigure}
    \end{minipage}
    \begin{minipage}[c]{0.19\textwidth}
 \captionsetup{justification=raggedright, singlelinecheck=false}
        \subcaption{Synboost}
    \end{minipage}

    \begin{minipage}[c]{0.8\textwidth}
        \begin{subfigure}{0.32\textwidth}
            \includegraphics[width=\textwidth]{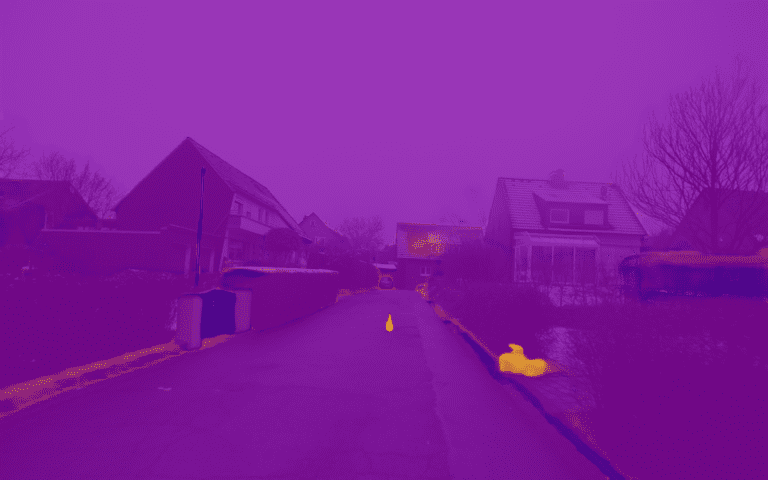}
        \end{subfigure}
        \begin{subfigure}{0.32\textwidth}
            \includegraphics[width=\textwidth]{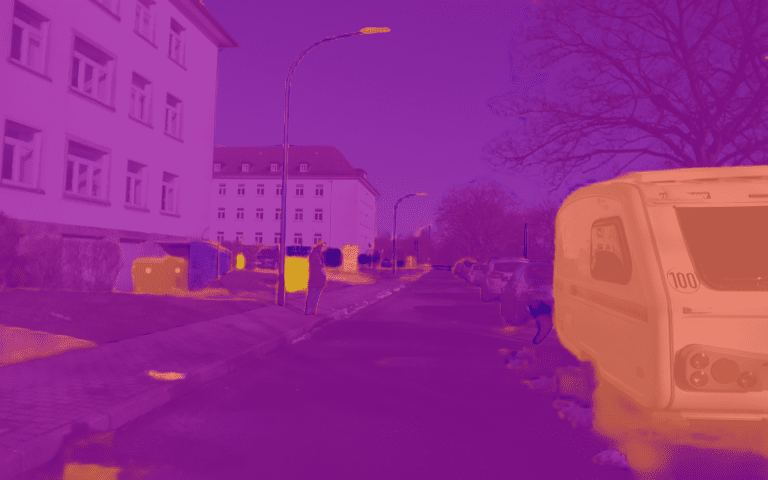}
        \end{subfigure}
        \begin{subfigure}{0.32\textwidth}
            \includegraphics[width=\textwidth]{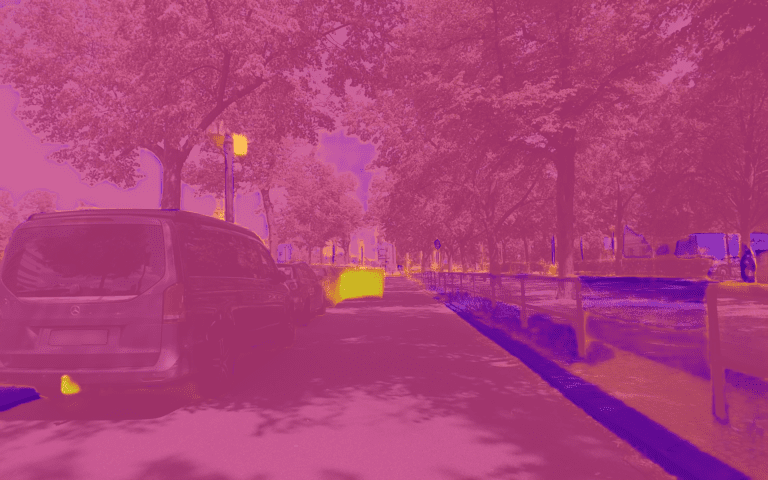}
        \end{subfigure}
    \end{minipage}
    \begin{minipage}[c]{0.19\textwidth}
 \captionsetup{justification=raggedright, singlelinecheck=false}
        \subcaption{UNO}
    \end{minipage}
   \caption{Random picked frame with OoD-object showing baseline methods results. As brighter the color, as higher the uncertainty value. }
    
    \label{fig:examplebaselinemethods_image}
\end{figure*}

\begin{figure*}[h]

    \begin{minipage}[c]{0.8\textwidth}
    \begin{subfigure}{0.32\textwidth}
        \includegraphics[width=\textwidth]{figures/example_prediction/rgb_000061.png}
    \end{subfigure}
    \begin{subfigure}{0.32\textwidth}
        \includegraphics[width=\textwidth]{figures/example_prediction/rgb_000051.png}
    \end{subfigure}
    \begin{subfigure}{0.32\textwidth}
        \includegraphics[width=\textwidth]{figures/example_prediction/original.png}
    \end{subfigure}
    \end{minipage}
    \begin{minipage}[c]{0.19\textwidth}
 \captionsetup{justification=raggedright, singlelinecheck=false}
        \subcaption{RGB images}
        \end{minipage}

    \begin{minipage}[c]{0.8\textwidth}
        \begin{subfigure}{0.32\textwidth}
            \includegraphics[width=\textwidth]{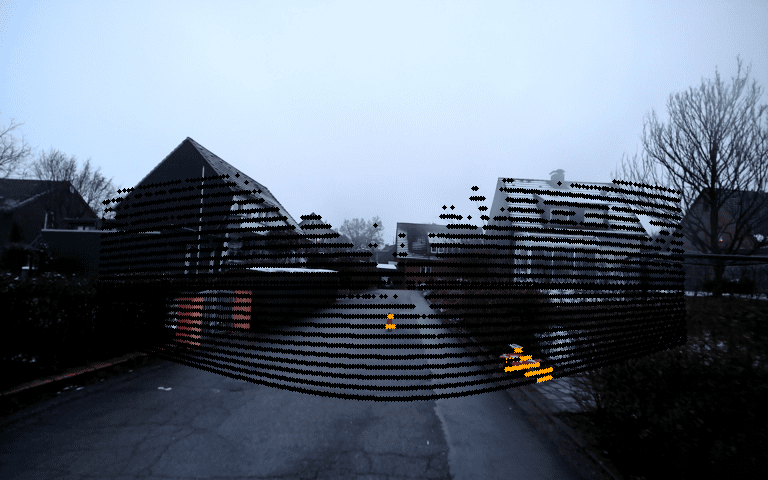}
        \end{subfigure}
        \begin{subfigure}{0.32\textwidth}
            \includegraphics[width=\textwidth]{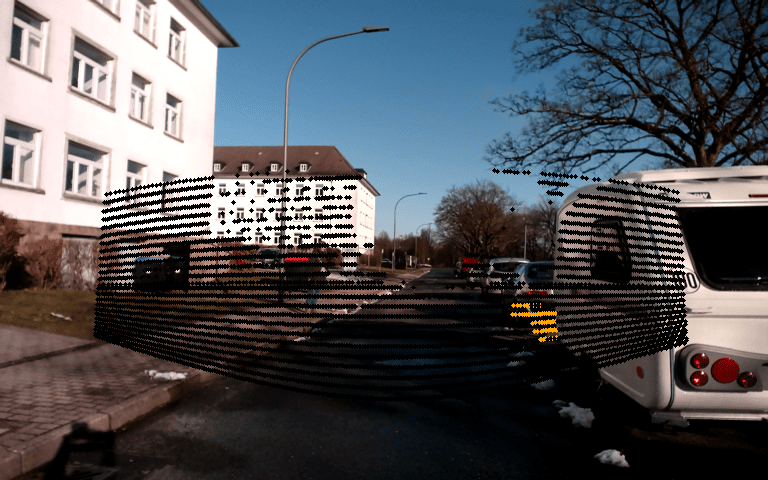}
        \end{subfigure}
        \begin{subfigure}{0.32\textwidth}
            \includegraphics[width=\textwidth]{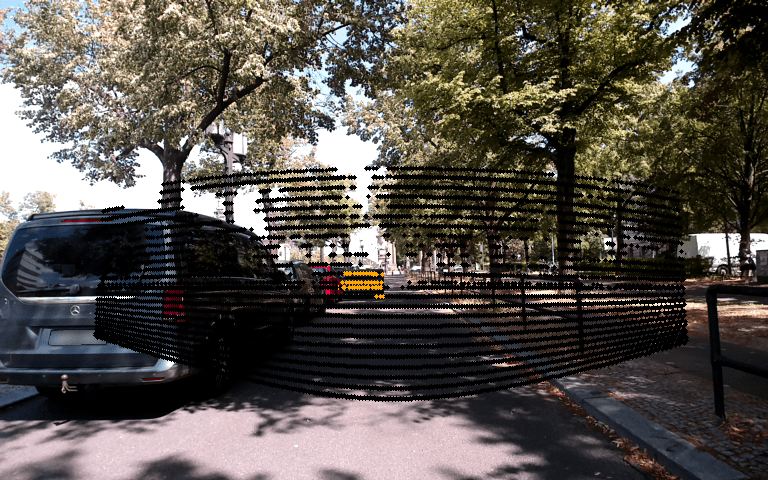}
        \end{subfigure}
    \end{minipage}
    \begin{minipage}[c]{0.19\textwidth}
 \captionsetup{justification=raggedright, singlelinecheck=false}
        \subcaption{Annotated OoD object for LiDAR data}
    \end{minipage}
    
    \begin{minipage}[c]{0.8\textwidth}
        \begin{subfigure}{0.32\textwidth}
            \includegraphics[width=\textwidth]{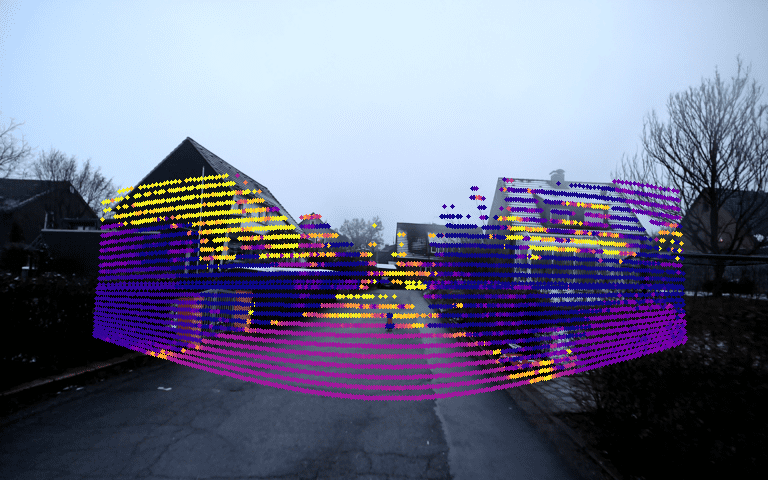}
        \end{subfigure}
        \begin{subfigure}{0.32\textwidth}
            \includegraphics[width=\textwidth]{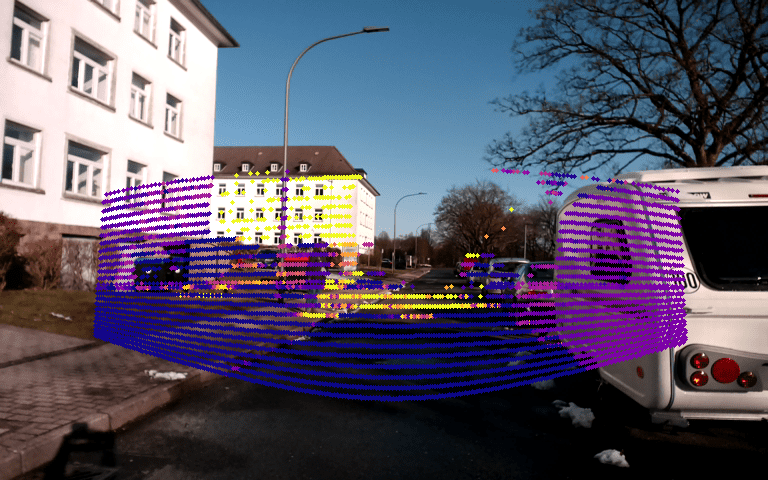}
        \end{subfigure}
        \begin{subfigure}{0.32\textwidth}
            \includegraphics[width=\textwidth]{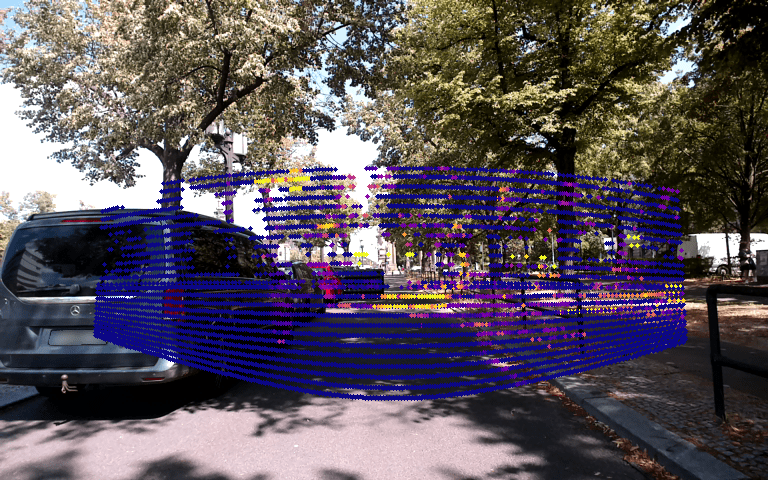}
        \end{subfigure}
    \end{minipage}
    \begin{minipage}[c]{0.19\textwidth}
 \captionsetup{justification=raggedright, singlelinecheck=false}
        \subcaption{Entropy}
    \end{minipage}

    \begin{minipage}[c]{0.8\textwidth}
        \begin{subfigure}{0.32\textwidth}
            \includegraphics[width=\textwidth]{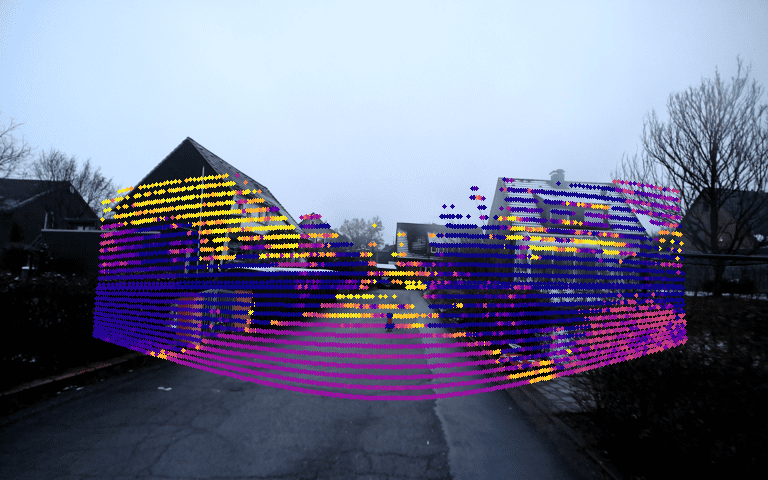}
        \end{subfigure}
        \begin{subfigure}{0.32\textwidth}
            \includegraphics[width=\textwidth]{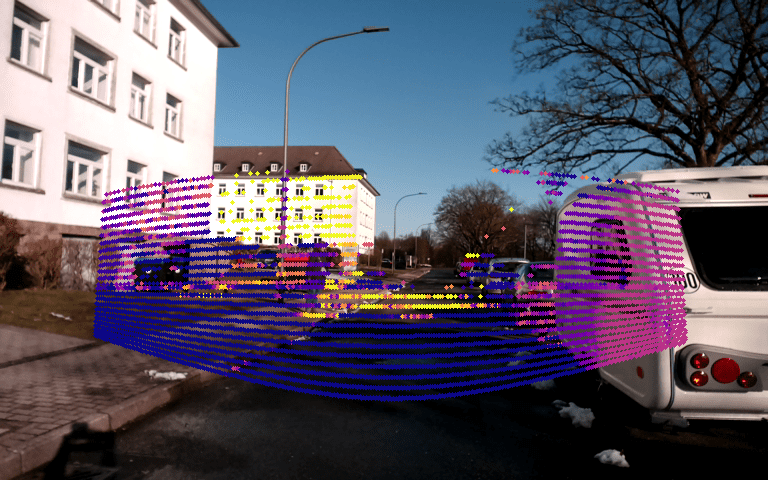}
        \end{subfigure}
        \begin{subfigure}{0.32\textwidth}
            \includegraphics[width=\textwidth]{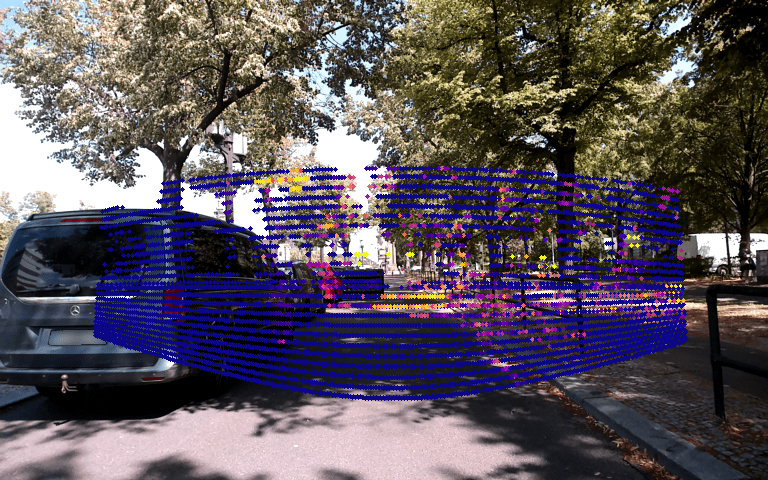}
        \end{subfigure}
    \end{minipage}
    \begin{minipage}[c]{0.19\textwidth}
 \captionsetup{justification=raggedright, singlelinecheck=false}
        \subcaption{Maximized Softmax}
    \end{minipage}

    \begin{minipage}[c]{0.8\textwidth}
        \begin{subfigure}{0.32\textwidth}
            \includegraphics[width=\textwidth]{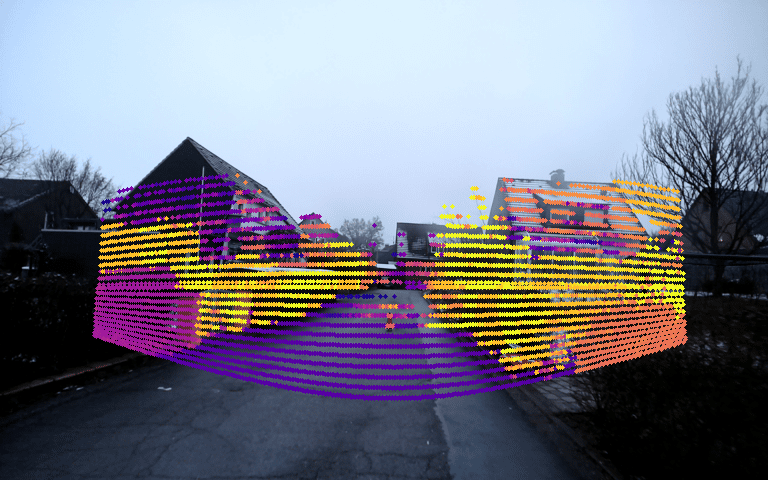}
        \end{subfigure}
        \begin{subfigure}{0.32\textwidth}
            \includegraphics[width=\textwidth]{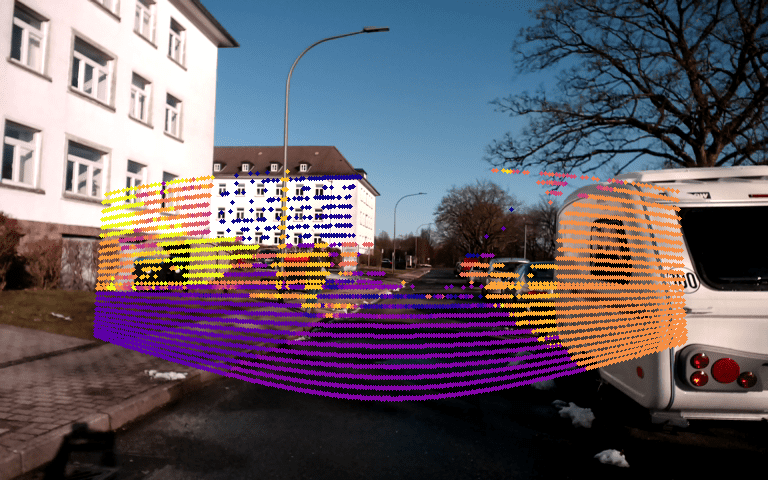}
        \end{subfigure}
        \begin{subfigure}{0.32\textwidth}
            \includegraphics[width=\textwidth]{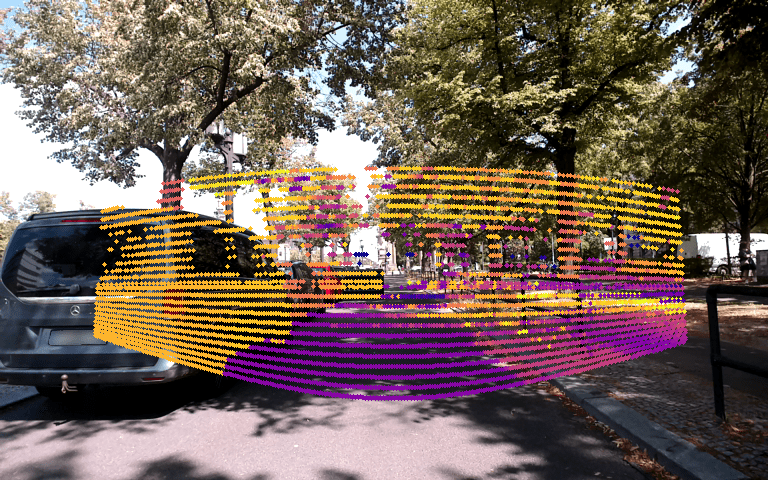}
        \end{subfigure}
    \end{minipage}
    \begin{minipage}[c]{0.19\textwidth}
 \captionsetup{justification=raggedright, singlelinecheck=false}
        \subcaption{RbA}
    \end{minipage}
    \caption{Random picked frame with OoD-object showing baseline methods results. As brighter the color, as higher the uncertainty value. For LiDAR data, we map the 3D point clouds into the image space, to obtain an image connection.}
    
    \label{fig:examplebaselinemethods_lidar}
\end{figure*}

\Cref{fig:examplebaselinemethods_image} and \cref{fig:examplebaselinemethods_lidar} show an exemplary output of all baseline methods. 
The LiDAR data is mapped into the image for better visibility only. For images, maximized softmax predicts more the shapes as uncertain as the object itself. For maximized entropy the surrounding of the OoD object as well as the OoD object itself has a high uncertainty score. From this it follows, that maximized entropy predict the OoD objects, however it also predict a lot of non-OoD objects as OoD objects. For SynBoost, less surrounding is predicted as OoD. UNO shows the strongest performance and show that the object can be predicted as OoD without having a strong uncertainty prediction in surrounding. However, UNO shows also that the surrounding is much more complex. For LiDAR, RbA shows that all objects except the road are detected as OoD. However for maximized softmax and entropy only less points provide a high uncertainty score. This indicates that maximized softmax and entropy overlook the true OoD object, while RbA predict almost anything as OoD. The example shows also the different and difficult lighting condition which occur normally in the real-world. It complicates the task, also for a human to detect the object. 

\section{Evaluation Server and Auxiliary Modalities}
After the review process, we will provide a Leaderboard to test methods on the withhold test data. Depending on the metric the methods can be adjust in their order, by clicking to any metric. The team name of the submission team and the submission date is announced. We provide separate metrics for LiDAR and images, however it is possible to use both data for a fusion. 

\begin{figure*}[h]
    \centering
    \begin{subfigure}[t]{0.48\textwidth}
        \includegraphics[width=\textwidth]{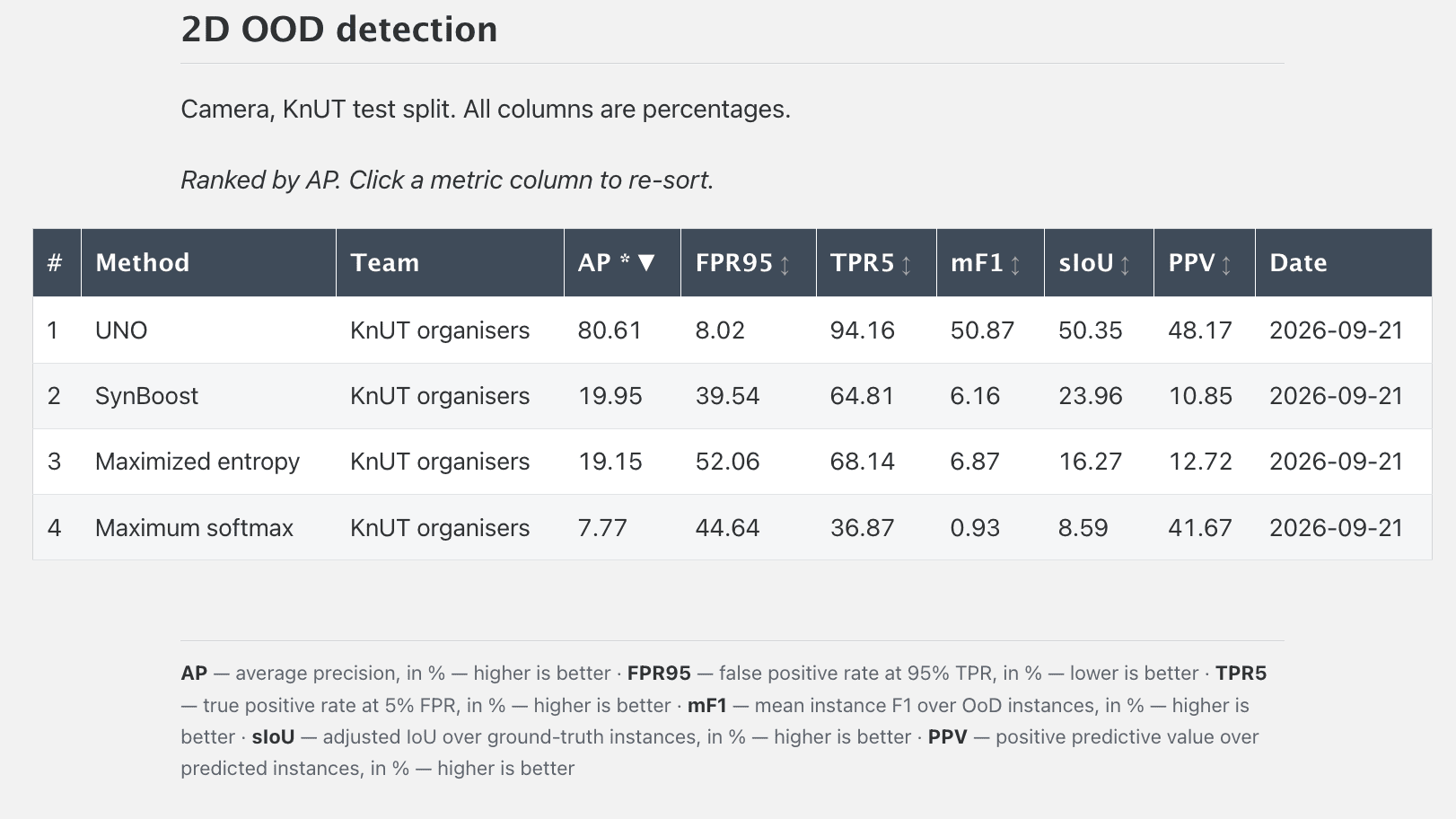}
        \caption{Image detection}
    \end{subfigure}
    \begin{subfigure}[t]{0.48\textwidth}
        \includegraphics[width=\textwidth]{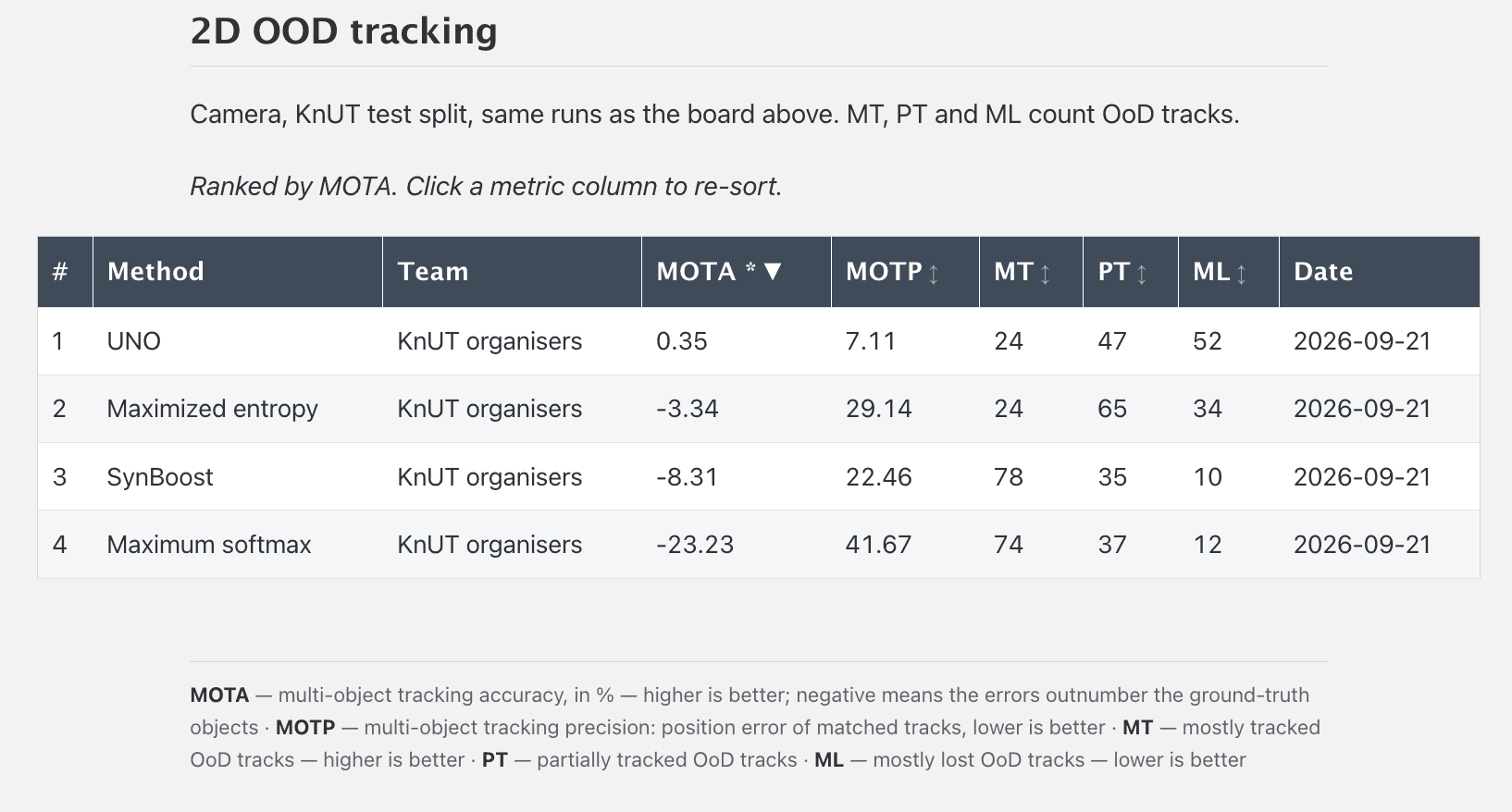}
        \caption{Image tracking}
    \end{subfigure}
    \begin{subfigure}[t]{0.48\textwidth}
        \includegraphics[width=\textwidth]{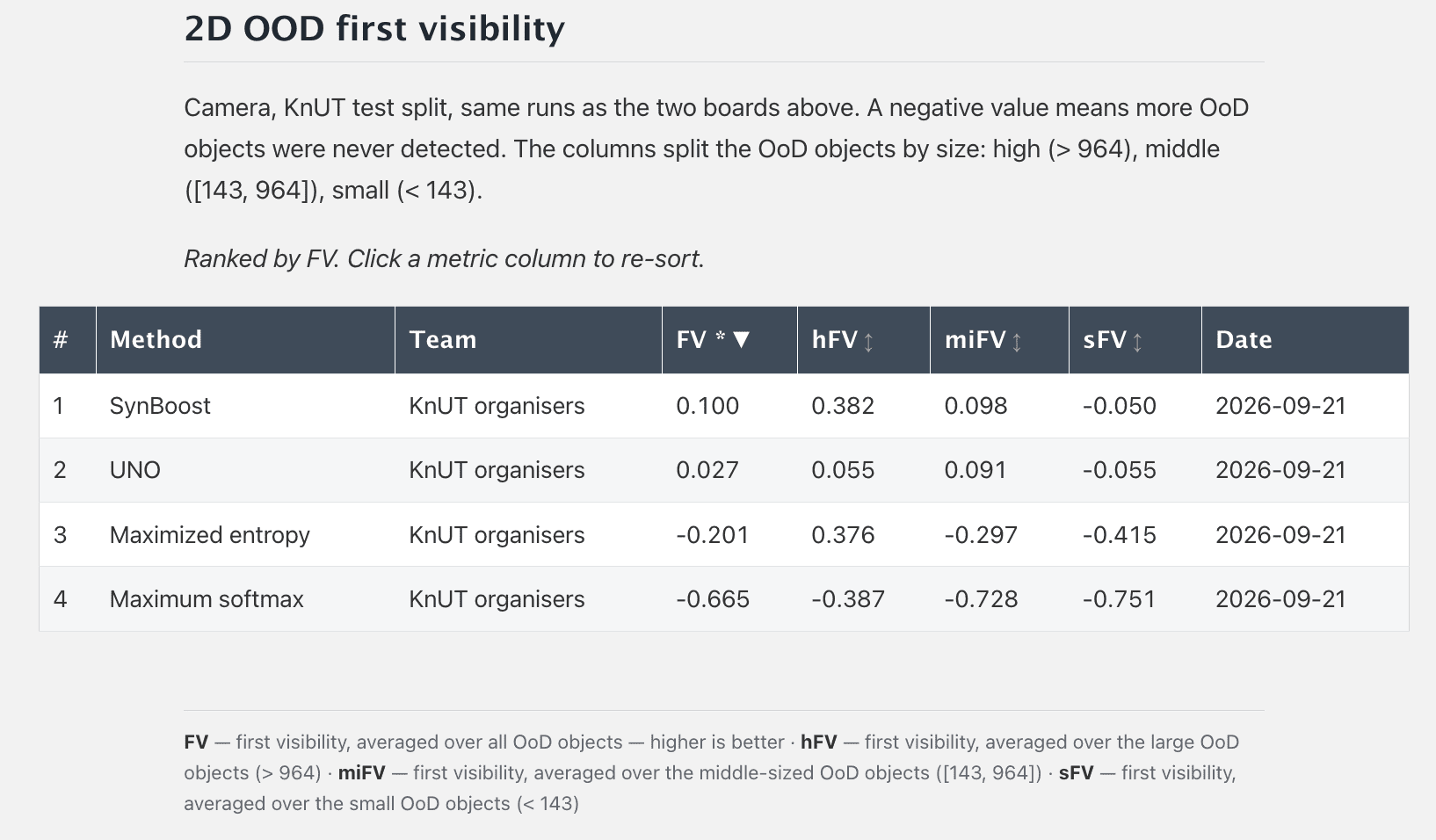}
        \caption{Image early-recognition}
    \end{subfigure}
    \begin{subfigure}[t]{0.48\textwidth}
        \includegraphics[width=\textwidth]{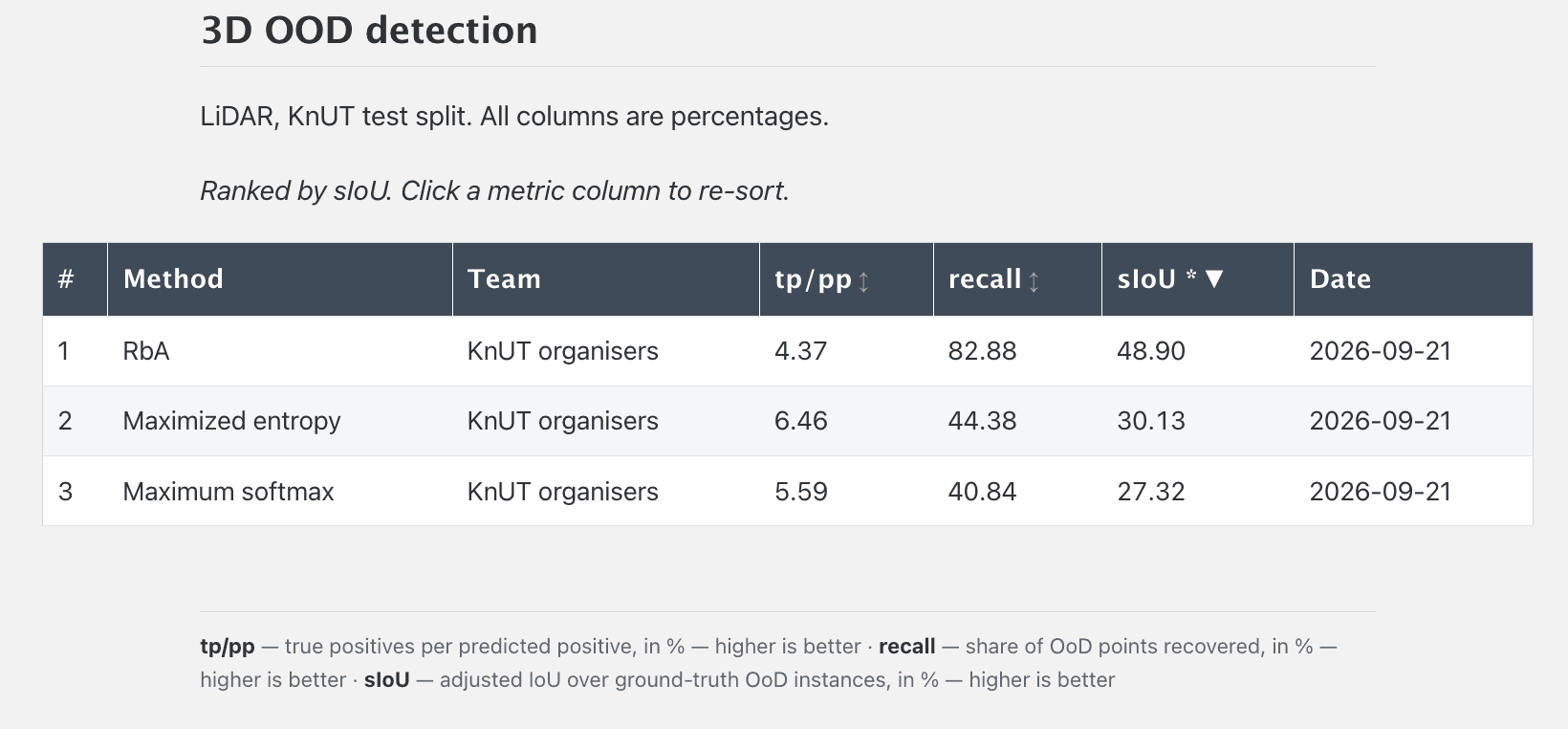}
        \caption{LiDAR detection}
    \end{subfigure}
    \begin{subfigure}[t]{0.48\textwidth}
        \includegraphics[width=\textwidth]{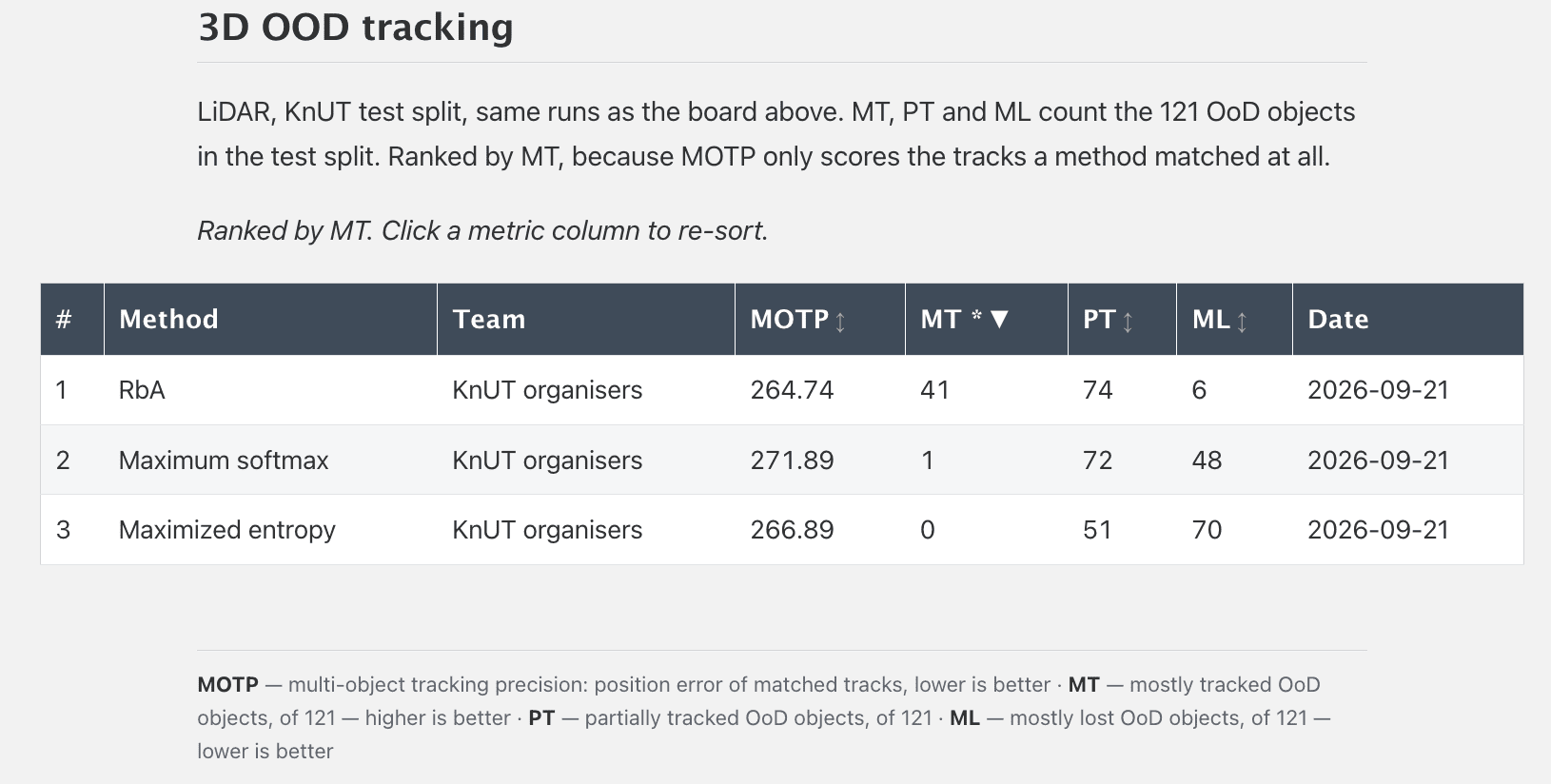}
        \caption{LiDAR tracking}
    \end{subfigure}
    \begin{subfigure}[t]{0.48\textwidth}
        \includegraphics[width=\textwidth]{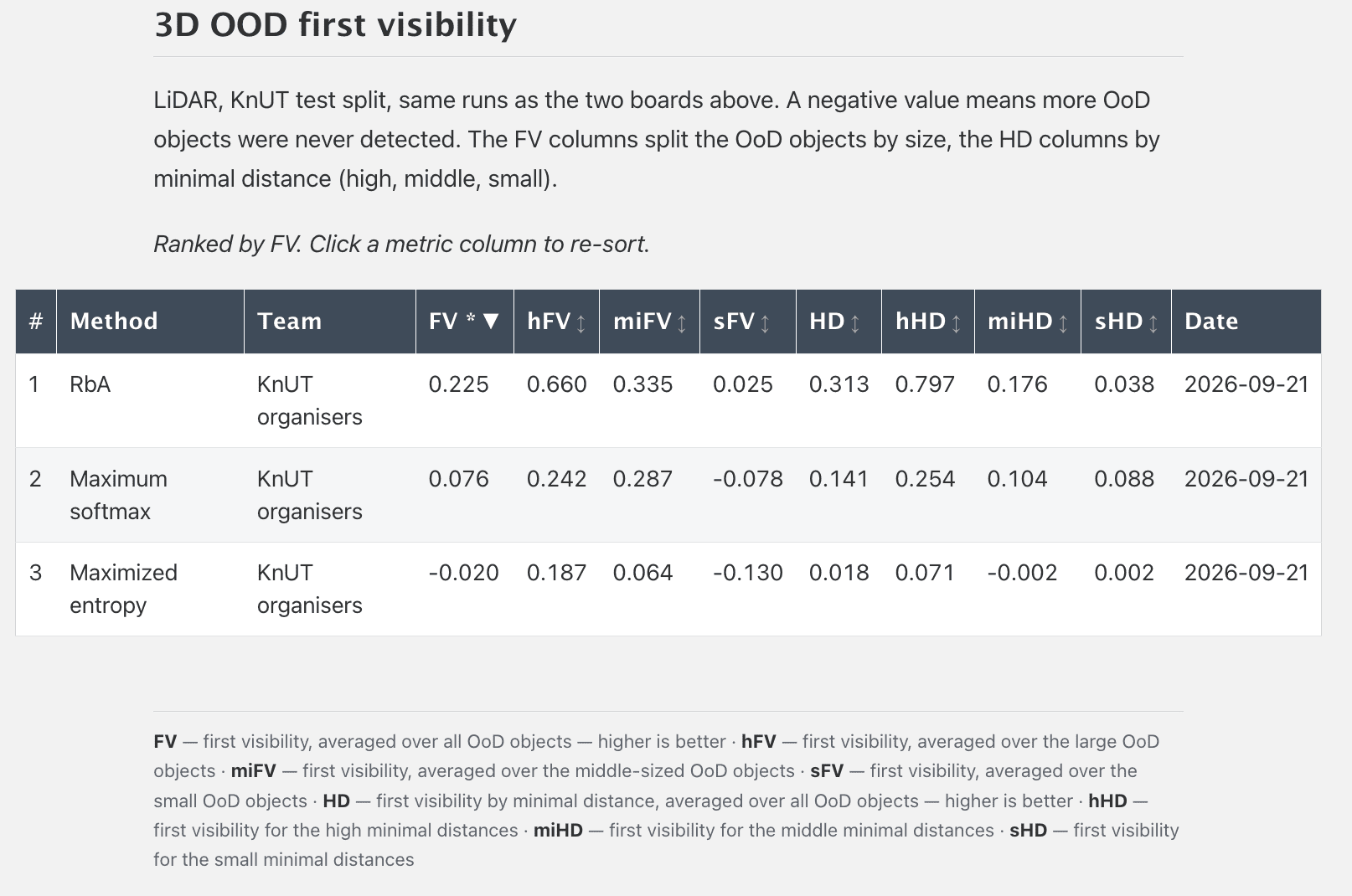}
        \caption{LiDAR early-recognition}
    \end{subfigure}
    \caption{Leaderboard screenshots of all metrics. We provide single leaderboard baselines for LiDAR and images.}
    \label{fig:leaderboard}
\end{figure*}
\section{Depth Images and RADAR point clouds}

\begin{figure*}
    \centering
    \begin{subfigure}[t]{0.48\textwidth}
        \includegraphics[width=\textwidth]{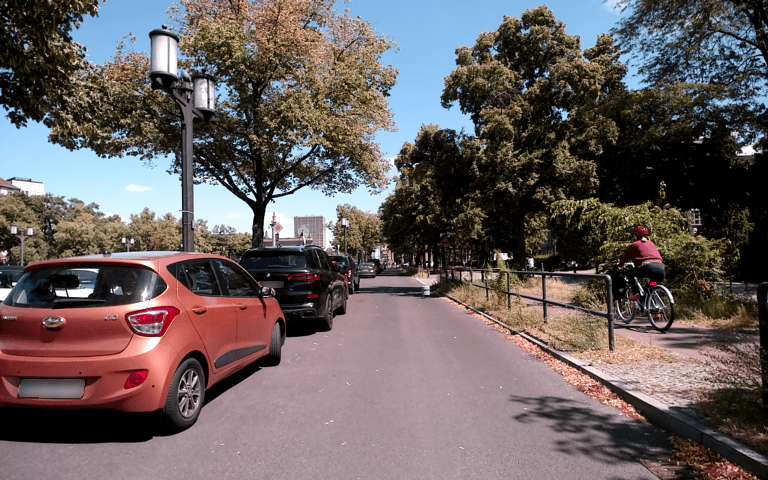}
        \caption{RGB-image from camera}
        \label{fig:rgbimagesup}
    \end{subfigure}
    \hfill
    \begin{subfigure}[t]{0.48\textwidth}
        \includegraphics[width=\textwidth]{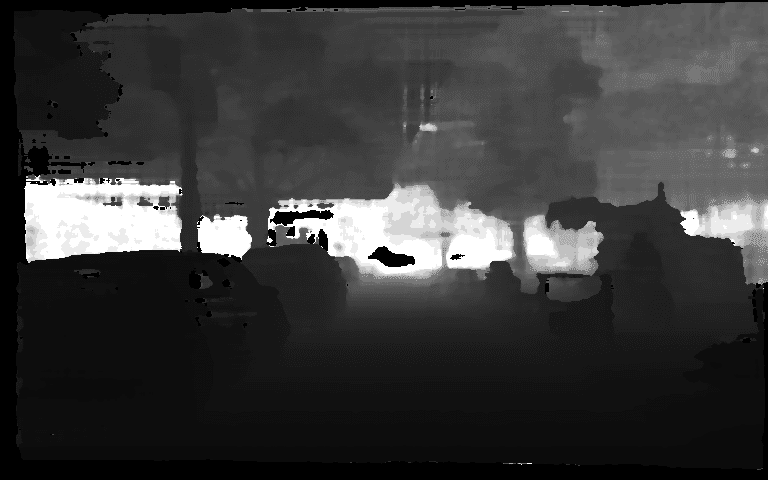}
        \caption{Depth-image from camera}
        \label{fig:depthimagesup}
    \end{subfigure}
    \caption{Images recorded by the camera. (a) Single camera recording RGB images. (b) Depth-image recorded by stereo monocular camera, synchronized and calibrated automatically to the RGB images. }
    \label{fig:camsup}
\end{figure*}
We provide further unlabeled data containing depth-images from the camera and RADAR point  clouds under \url{https://doi.org/10.5281/zenodo.25235654}. 
\Cref{fig:camsup} provide the output of the camera used for the recordings. RGB-image and depth-image are synchronized. The depth-image is computed over a stereo camera, containing two monocular cameras. Over disparity the depth-estimation is computed and saved. For further information we refer to the documentation of Luxonis~\citep{luxonisokdlr}. 
The RADAR provides $40$ horizontal points, providing information about its position, motion (only if the object is moving or not) and velocity. The radar data are saved in a pickle format. We highly encourage researchers to use this data and test how its performance are. We discard from using RADAR, since it is difficult to detect if an object is OoD or not, from obtaining only few information, or at most one point of the object. Furthermore, the distance information is already provided by the LiDAR image. However, those data can be used for a lot of different other research fields in the OoD detection domain.

\section{Dataset Card}
We follow \citep{gebru2021datasheetsdatasets} for answer questions regarding the dataset recording and conditions. 

\subsubsection{Motivation}
\begin{itemize}
    \item \textbf{For what purpose was the dataset created?} KnUT provides an anomaly dataset and is multi-modal and sequence-based. The dataset can be used to evaluate new methods in more realistic scenes for autonomous driving.
    \item \textbf{Who created the dataset and on behalf of which entitiy?} Will be answered after reviewing process.
    \item \textbf{Who funded the creation of the dataset} Will be answered after the reviewing process.
    \item \textbf{Any other comments} The dataset provides complex scenarios and evaluates detection and tracking tasks. 
\end{itemize}
\subsubsection{Compositions}
\begin{itemize}
    \item \textbf{What do the instances that comprise the dataset represent?} Real-world scenarios in sequence-based format. 
    \item \textbf{How many instances are there in total?} We provide $14$ validation sequences with $1799$ frames and $71$ test sequences with $7337$ frames for evaluation.
    \item \textbf{Does the dataset contain all possible instances or is it a sample of instances from a larger set?} It contains all possible instances, however not all will be published. The test data will be withhold for evaluation.
    \item \textbf{What data does each instance consist of?} Sequence-based image and LiDAR point clouds. 
    \item \textbf{Is there a label or target associated with each instance} For images we provide semantic and instance OoD annotations. For LiDAR point clouds we provide instance OoD annotations.
    \item \textbf{Is any information missing from individual instances?} No.
    \item \textbf{Are relationships between individual instances made explicit?}  Yes. OoD instances are assigned consistent instance IDs across frames, making the temporal correspondence of individual objects explicit. For the multi-modal data, corresponding OoD instances are also consistently identified across camera and LiDAR data.
    \item \textbf{Are there recommended data splits?} Yes, we provide a public validation set and a private test set. 
    \item \textbf{Are there any errors, sources of noise, or redundancies in the dataset?} 
    Minor annotation errors may remain despite manual verification and correction. LiDAR measurements can also contain noise or sparse observations due to the sensor characteristics and object distance. No intentional redundancies are included in the dataset.
    \item \textbf{Is the dataset self-contained, or does it link to or otherwise rely on external resources?} Yes, it is self-contained.
    \item \textbf{Does the dataset contain data that might be considered confidential?} No.
    \item \textbf{Does the dataset contain data that, if viewed directly, might be offensive, insulting, threatening, or might otherwise cause anxiety?} No.
    \item \textbf{Does the dataset identify any subpopulations?} No.
    \item \textbf{Is it possible to identify individuals, either directly or indirectly from the dataset?} No, we anonymized all persons and personal information such as license plates.
    \item \textbf{Does the dataset contain data that might be considered sensitive in any way?} No, we anonymized all persons and personal information such as license plates.
    \item \textbf{Any other comments?} No.
\end{itemize}
\subsubsection{Collection Process}
\begin{itemize}
    \item \textbf{How was the data associated with each instance acquired?} Directly observable.
    \item \textbf{What mechanisms or procedures were used to collect the data?} We used a camera and LiDAR sensor. Additionally we have a RADAR sensor producing RADAR points.
    \item \textbf{If the dataset is a sample from a larger set, what was the sampling strategy?} We have no larger set.
    \item \textbf{Who was involved in the data collection process and how were they compensated?}  Will be answered after reviewing process.
    \item \textbf{Over what timeframe was the data collected?} Over more than $9$ months.
    \item \textbf{Were any ethical review processes conducted?} No.
    \item \textbf{Did you collect the data from the individuals in question directly, or obtain it via third paries or other sources?} 
    The data were collected directly by the dataset authors through our own recording sessions. No data were obtained from third-party datasets or external sources.
    \item \textbf{Were the individuals in question notified about the data collection?} Yes, data collection was indicated by signs placed on the recording vehicle, informing people in the surrounding area that recording was taking place.
    \item \textbf{Did the individuals in question consent to the collection and us of their data?} The consent is silent agreement of the roads, and can be contradict via informing the authors. We provide a contradiction website which can be directly loaded during the recording. Those how are directly involved in the recording e.g.\ by placing object on the road sign an agreement. 
    \item \textbf{If consent was obtained, were the consenting individuals provided with a mechanism to revoke their consent in the future or for certain use?} Yes, we provide a contradiction website and informed the persons about it.
    \item \textbf{Has an analysis of the potential impact of the dataset and its use on data subject been conducted?} No.
\end{itemize}
\subsubsection{Preprocessing/cleaning/labeling}
\begin{itemize}
    \item \textbf{Was any preprocessing/cleaning/labeling of the data done?} We label the data for semantic segmentation (images) and instance segmentation for OoD objects (images and LiDAR). Detailed descriptions are done in \cref{ch:labeling} 
    \item \textbf{Was the "raw" data saved in addition to the preprocessed/cleaned/labeled data?} Yes, we provide it after review process.
    \item \textbf{Is the software that was used to preprocess/clean/label the data available?} Yes, we provide it in the supplementary material.
    \item \textbf{Any other comments?} No.
\end{itemize}
\subsubsection{Uses}
\begin{itemize}
    \item \textbf{Has the dataset been used for any tasks already?} We provide a baseline, however no other task were applied to this dataset.
    \item \textbf{Is there a repository that links to any or all papers or systems that use the dataset?} We provide a Leaderboard and repository after the reviewing process.
    \item \textbf{What (other) tasks could the dataset be used for?} All tasks, where LiDAR or image data are needed, e.g.\ Gaussian splatting. 
    \item \textbf{Is there anything about the composition of the dataset or the way it was collected and preprocessed/cleaned/labeled that might impact future uses?} No.
    \item \textbf{Are there tasks for which the dataset should not be used?} No.
    \item \textbf{Any other comments?} No.
\end{itemize}
\subsubsection{Distribution}
\begin{itemize}
    \item \textbf{Will the dataset be distributed to third parties outside of the entity on behalf of which the dataset was created?} Yes, we will publish it for the research community.
    \item \textbf{How will the dataset will be distributed?} Over common dataset platforms. 
    \item \textbf{When will the dataset be distributed?} After the reviewing process.
    \item \textbf{Will the dataset be distributed under a copyright or other intellectual property (IP) license, and/or under applicable terms of use (ToU)? } By a CC BY 4.0 license.
    \item \textbf{Have any third parties imposed IP-based or other restrictions on the data associated with the instances?} No.
    \item \textbf{Do any export controls or other regulatory restrictions apply to the dataset or to individual instances?} No.
    \item \textbf{Any other comments?} No.
\end{itemize}
\subsubsection{Maintenance}
\begin{itemize}
    \item \textbf{Who will be supporting/hosting/maintaining the dataset?} We will answer it after reviewing process.
    \item \textbf{How can the owner/curator/manager of the dataset be contacted?} We will provide a contact formula in the Leaderboard and on the download website.
    \item \textbf{Is there an erratum?} No.
    \item \textbf{Will the dataset be updated?} Not yet planned.
    \item \textbf{If the dataset relates to people, are there applicable limits on the retention of the data associated with the instances?} The dataset does not relate to people. 
    \item \textbf{Will older versions of the dataset continue to be supported/hosted/maintained?} There are no older versions, a updated version is not planned. 
    \item \textbf{If others want to extend/augment/build on/contribute to the dataset, is there a mechanism for them to do so?} The validation data are public and can be used for it. The test data will be not published at all. 
    \item \textbf{Any other comments?} No.
\end{itemize}

\end{document}